\documentclass[letterpaper]{article}
\usepackage[preprint]{aaai2027}
\usepackage[hyphens]{url}
\usepackage{graphicx}
\usepackage{natbib}
\usepackage{caption}
\usepackage{amsmath}
\usepackage{amssymb}
\usepackage{booktabs}
\usepackage{tabularx}
\usepackage{placeins}
\usepackage{colortbl}

\DeclareMathOperator*{\argmin}{arg\,min}
\newcolumntype{L}[1]{>{\raggedright\arraybackslash}p{#1}}

\title{Learning Where to Learn: Scenario Evolution for Multi-Agent Pathfinding}
\author{Artem~Pshenitsyn$^{1, 2}$, Anton~Andreychuk$^1$, Konstantin~Yakovlev$^{1, 3}$,
  Aleksandr~Panov$^{1, 2}$, Alexey~Skrynnik$^{1, 2}$}
\affiliations{CogAI Lab$^1$,  MIRAI$^2$,  SPbU$^3$\\ 
pshenitsyn@cogailab.com}

\begin{document}

\maketitle

\begin{abstract}
Multi-Agent Pathfinding (MAPF) is a fundamental coordination problem in which multiple agents must navigate to individual goals without collisions. Learning-based solvers shift much of the computation from online planning to offline training by learning decentralized policies from expert trajectories, and large-scale imitation learning has produced increasingly capable MAPF models. However, predefined scenario families can leave some coordination problems underrepresented in the training data. When those problems arise on unfamiliar maps, the learned policy may struggle to guide all agents to their goals. To expose agents to a wider range of coordination problems during training, we introduce Evo-MAPF, an LLM-guided evolutionary framework that synthesizes executable code for procedural MAPF scenario generators. The performance gap between the policy and the expert guides fine-tuning allocation, and validation sum-of-costs reduction scores adapted generators and governs policy updates. We fine-tune a state-of-the-art learnable MAPF policy on expert demonstrations from the evolved generators while keeping its architecture fixed. The fine-tuned policy matches or exceeds the original policy's success rate in every held-out test setting, with gains of up to 59.4 percentage points. On solved scenarios, it also reduces relative sum of costs by up to 52\%.
\end{abstract}

\begin{links}
  \link{Project}{https://cognitiveaisystems.github.io/Evo-MAPF}
  \link{Code}{https://github.com/CognitiveAISystems/Evo-MAPF}
\end{links}

\section{Introduction}

Multi-Agent Pathfinding (MAPF) asks a team of agents to reach individual goals
without collisions in applications such as automated warehouses,
transportation systems, multi-robot fleets, and games
\citep{stern2019mapf}. Solving MAPF optimally is NP-hard, and centralized
planning becomes increasingly costly as team size and interaction density
grow. Learnable MAPF~\citep{sartoretti2019primal}
instead shifts computation to offline training and executes decentralized
policies from local observations at low inference cost, motivating models that
generalize across maps and agent populations.

\begin{figure}[!t]
    \centering
    \includegraphics[width=0.98\linewidth]{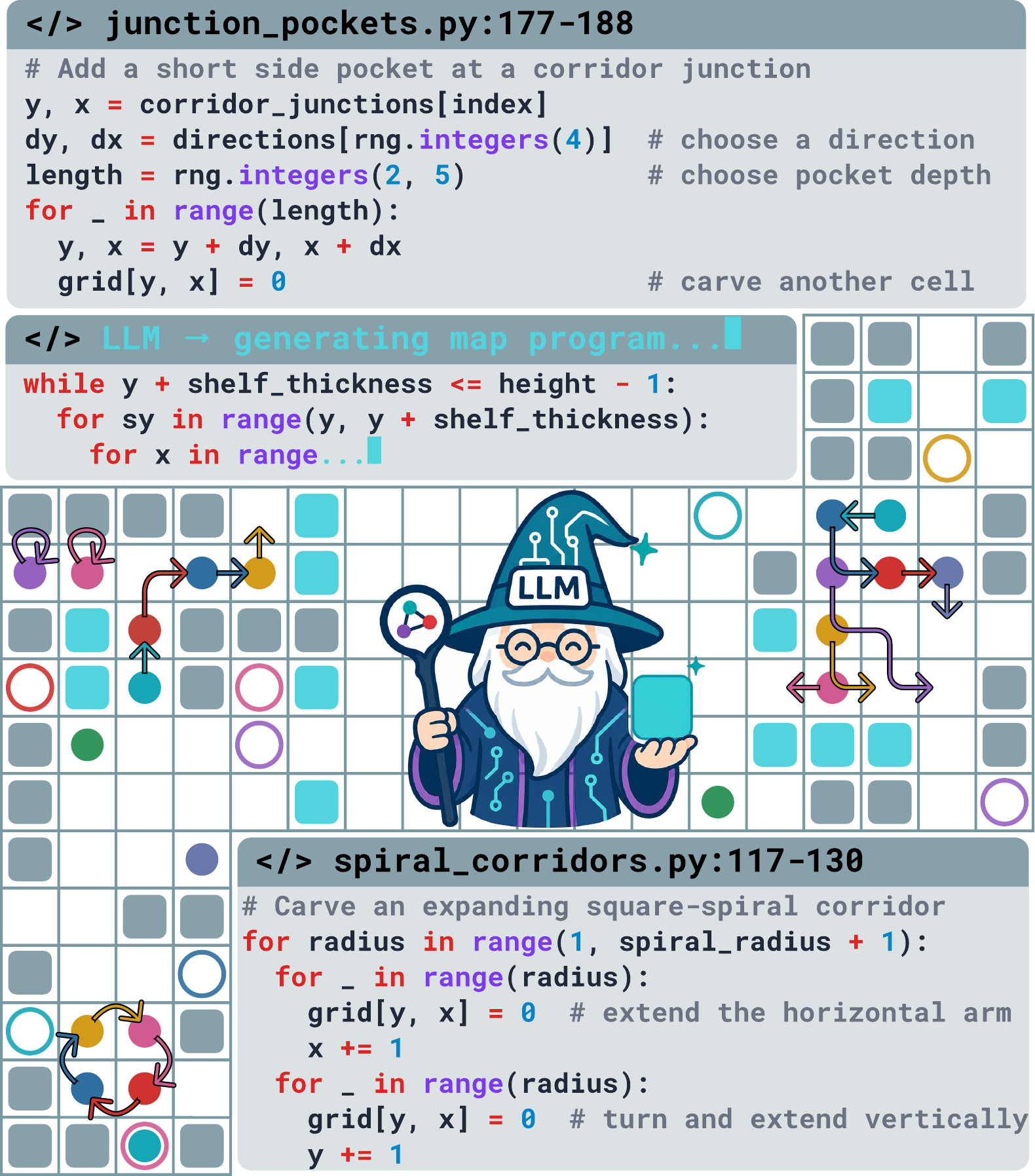}
    \caption{LLM-guided procedural scenario discovery. Evolved generators
    produce expert MAPF demonstrations and are selected through downstream
    fine-tuning performance.}
    \label{fig:graphical-abstract}
\end{figure}

Recent learnable MAPF systems use imitation learning from expert trajectories
\citep{mapfgpt2024,lcmpaf2026}, while MAPF-GPT-DDG further improves a
pretrained policy through active fine-tuning \citep{mapfgptddg2025}. Their
performance nevertheless remains shaped by the scenarios represented in the
training and fine-tuning data.

MAPF data-generation pipelines typically rely on manually selected scenario
generators, most commonly random and maze-like maps. These choices determine
which joint configurations and local multi-agent interactions appear in expert
trajectories and how frequently they occur. A fixed training distribution may
therefore limit a general-purpose MAPF policy when test tasks differ
substantially from training. We study whether procedural scenario generators
can instead be optimized while the expert, policy architecture, scenario
sampler, and fine-tuning procedure remain fixed.

We introduce Evo-MAPF, an evolutionary framework guided by large language
models (LLMs) that synthesizes executable Python generators for MAPF training scenarios
(Figure~\ref{fig:graphical-abstract}). An expert solves scenarios sampled from each
selected generator. We fine-tune the policy on those solutions and use its
validation score to guide the next round of generator search. We apply the framework to LC-MAPF, the current state-of-the-art
learnable MAPF solver \citep{lcmpaf2026}. In our results, Evo-MAPF refers to the fine-tuned LC-MAPF policy.
Fine-tuning improves its success rate by up to 59.4 percentage points and reduces
success-conditioned Relative SoC by up to 52\% on test scenarios with up to
512 agents (while our generator-specific fine-tuning uses only 32 agents).

Our contributions are:
\begin{itemize}
  \item We introduce an LLM-guided evolutionary framework that synthesizes
  executable Python generators for MAPF training scenarios. Generated scenarios
  are converted into expert demonstrations and used to fine-tune a learnable MAPF policy, while
  its improvement guides the search toward more useful training
  distributions.
  \item We fine-tune LC-MAPF, the current
  state-of-the-art learnable MAPF model, without changing its architecture.
  Across held-out scenarios with up to 512 agents, Evo-MAPF improves success
  rate by up to 59.4 percentage points and reduces success-conditioned
  Relative SoC by up to 52\% under the reported direct-execution protocol.
  \item We release a collection of procedural generators, their
  expert trajectories, and a derived corpus of approximately one billion
  expert observation-action pairs. Each generator defines a seed-varying
  family of MAPF scenarios, providing reusable programs for generating
  additional training data.\footnote{\url{https://huggingface.co/datasets/Square596/Evo-MAPF}}
\end{itemize}

\section{Background}

\subsection{Problem Setting}

We consider classical Multi-Agent Pathfinding on an undirected four-neighbor
grid graph $G=(V,E)$, whose vertices are traversable cells and whose edges
connect orthogonally adjacent cells \citep{stern2019mapf}. A MAPF instance is
a tuple $\mathcal{I}=(G,\mathbf{s},\mathbf{g})$ for a set of agents
$\mathcal{A}=\{1,\ldots,n\}$, where
$\mathbf{s}=(s^1,\ldots,s^n)$ and $\mathbf{g}=(g^1,\ldots,g^n)$ are
respectively the pairwise-distinct start and goal vertices. Time is discretized
into timesteps.
A path for agent $i$ is a sequence
$p^i=(v_0^i,v_1^i,\ldots)$ with $v_0^i=s^i$, where each action either waits,
$v_{\tau+1}^i=v_\tau^i$, or moves along an edge,
$(v_\tau^i,v_{\tau+1}^i)\in E$, and the agent eventually reaches $g^i$ and
remains there.

A joint plan $P=\{p^1,\ldots,p^n\}$ is valid if it contains neither a vertex
conflict, $v_\tau^i=v_\tau^j$, nor an edge conflict,
$v_\tau^i=v_{\tau+1}^j \land v_{\tau+1}^i=v_\tau^j$, for any distinct agents
$i,j$ and timestep $\tau$. Let $T_i$ be the first timestep after which agent
$i$ remains at its goal. The MAPF problem is to find a valid joint plan that
minimizes the sum of costs
\begin{equation}
  \operatorname{SoC}(P)=\sum_{i=1}^{n} T_i
  \label{eq:mapf-soc}
\end{equation}
We refer to an instance $\mathcal{I}$ as a MAPF scenario. When learned solvers
are evaluated under a finite execution horizon, complete success rate (CSR) is
the fraction of scenarios in which all agents reach their goals within the
horizon, while individual success rate (ISR) is the fraction of agents that
reach their goals within the horizon. Higher CSR and ISR and lower SoC indicate
better performance.

MAPF can equivalently be viewed as sequential decision-making. A centralized
solver selects a joint action from the global configuration of all agents. A
learnable decentralized solver instead executes a homogeneous policy shared by
the agents, with each action determined from the agent's local observation
and, when available, messages from nearby agents. This formulation shifts much
of the computation from repeated online planning to offline policy learning.

\subsection{Imitation Learning}

Imitation learning trains a parameterized policy $\pi_\theta$ to reproduce the
decisions of an expert solver $\mathcal{E}$. Given a training scenario, the
expert produces a conflict-free joint trajectory
$\{(\mathbf{q}_\tau,\mathbf{a}_\tau)\}_{\tau=0}^{T-1}$, where $T$ is the number of joint actions,
$\mathbf{q}_\tau$ is the configuration of all agents and
$\mathbf{a}_\tau$ is the corresponding joint action. To train a decentralized
policy, each joint decision is decomposed into the local observation
$o_\tau^i$ available to agent $i$ and its expert action $a_\tau^i$. The collection
of these observation-action pairs across scenarios, agents, and timesteps
forms the demonstration dataset $\mathcal{D}$.

Behavioral cloning minimizes the negative log-likelihood of the expert
actions:
\begin{equation}
  \mathcal{L}_{\mathrm{BC}}(\theta;\mathcal{D})
  =-\mathbb{E}_{(o,a)\sim\mathcal{D}}\log\pi_\theta(a\mid o)
  \label{eq:behavioral-cloning}
\end{equation}
When the policy includes learned communication, its message representations
are optimized end-to-end through the same action-prediction objective and do
not require separate expert labels.

The training scenarios therefore determine which joint configurations and
coordination decisions the expert contributes to $\mathcal{D}$. Scenario
design is consequently part of the learning problem even when the expert,
policy architecture, and optimization procedure are held fixed.

Fine-tuning begins from pretrained parameters and incorporates an additional
demonstration dataset without repeating full pretraining. Its effect depends on
the observations and expert decisions contributed relative to the current
policy: equally valid expert trajectories can provide different supervision
when drawn from different scenarios. The quality of a scenario source is
therefore determined not only by solvability or expert cost, but also by the
policy improvement induced after its demonstrations are incorporated. This
downstream response provides a policy-grounded criterion for evaluating
procedural generators.

\begin{figure*}[t]
\centering
\includegraphics[width=\textwidth]{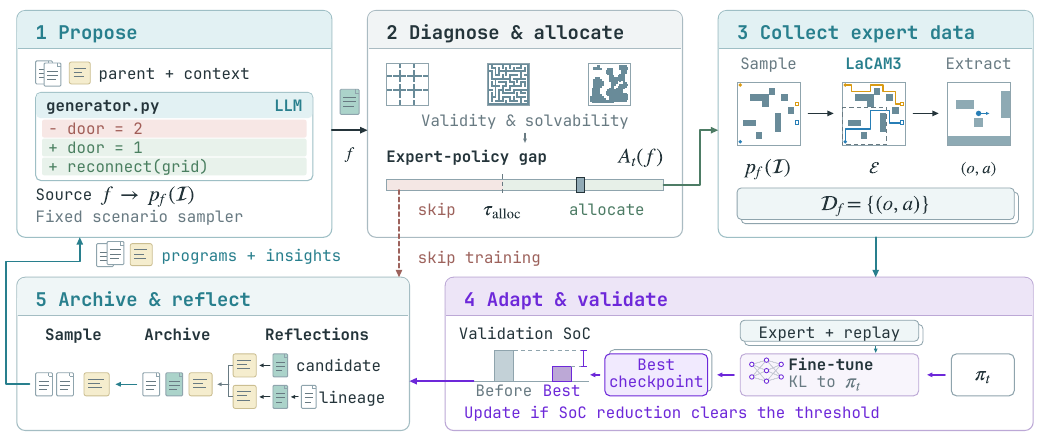}
\caption{Overview of the Evo-MAPF framework. The expert--policy gap determines when to collect
LaCAM3 demonstrations and fine-tune with replay and KL regularization.
The SoC reduction on a fixed validation set scores the generator and determines
whether to update the policy. Every candidate contributes to the archive and reflection.}
\label{fig:evolution-process}
\end{figure*}

\section{Evo-MAPF}
\label{sec:method}

Evo-MAPF couples procedural scenario discovery with imitation learning to
improve a decentralized MAPF policy. Evolution proposes a \emph{candidate},
defined as Python source code for a procedural map generator. A candidate that
satisfies the interface and executes successfully defines a \emph{generator};
otherwise, its code and evaluation errors remain search feedback. Valid
generators induce scenario distributions from which an expert provides
demonstrations, and their effect on the learned policy closes the loop between
generator evolution and MAPF learning (Figure~\ref{fig:evolution-process}).

\subsection{Procedural Training Distributions}

Each generator $f$ is an executable program that stochastically produces a
traversable-cell layout and thereby an undirected grid graph $G=(V,E)$ as
defined in the Problem Setting. We write $p_f(G)$ for the induced graph
distribution. Given an agent count $n$, a fixed scenario sampler draws
pairwise-distinct starts and goals on $G$, producing
\begin{equation}
  \begin{aligned}
    G &\sim p_f(G)\\
    (\mathbf{s},\mathbf{g})
      &\sim p(\mathbf{s},\mathbf{g}\mid G,n)\\
    \mathcal{I} &= (G,\mathbf{s},\mathbf{g})
      \sim p_f(\mathcal{I})
  \end{aligned}
  \label{eq:generator-scenario-distribution}
\end{equation}
The generator therefore changes the distribution of MAPF scenarios while
leaving the transition and collision rules, scenario sampler, expert solver,
and policy architecture fixed.

When $f$ is selected for policy adaptation, the expert $\mathcal{E}$ solves
scenarios sampled from $p_f(\mathcal{I})$. Let
$(o_{k,\tau}^i,a_{k,\tau}^i)$ denote the local observation and expert action of agent
$i$ at timestep $\tau$ of the $k$th retained trajectory, of length $T_k$.
The resulting demonstration dataset over $N_f$ trajectories is
\begin{equation}
  \mathcal{D}_f=
  \biguplus_{k=1}^{N_f}\ \biguplus_{\tau=0}^{T_k-1}\ \biguplus_{i\in\mathcal{A}}
  \bigl\{(o_{k,\tau}^i,a_{k,\tau}^i)\bigr\}
  \label{eq:generator-demonstrations}
\end{equation}
Here $\uplus$ preserves repeated observation-action pairs. Changing $f$ changes which local observations and expert actions appear in
$\mathcal{D}_f$ and how often the policy encounters them during fine-tuning.

\subsection{Generator Diagnostics and Training Allocation}

Downstream policy improvement is available only after demonstration collection
and fine-tuning and provides little information about generator failures.
Evo-MAPF therefore supplements it with structural and solver-level diagnostics
that guide mutation and reflection and help allocate fine-tuning.

Each sampled output must define a nonempty rectangular grid with valid free and
blocked cells. We also check connectivity $C(f)$ and expert solvability (Appendix~D).

Expert and policy behavior is measured on scenarios sampled from
$p_f(\mathcal{I})$. We denote the current policy's mean complete and individual
success rates by $\operatorname{CSR}_{\pi_t}(f)$ and
$\operatorname{ISR}_{\pi_t}(f)$, and its aggregate solution cost by
$\operatorname{SoC}_{\pi_t}(f)$; expert quantities carry the subscript
$\mathcal{E}$. Together with structural validity and $C(f)$, these metrics
distinguish uninformative, unsolvable, and challenging generators. Sampling
and aggregation details are given in the Appendix.

To decide which generators justify demonstration collection and policy
adaptation, Evo-MAPF compares the expert and current policy on scenarios drawn
from $p_f(\mathcal{I})$. The fine-tuning allocation score combines their
success deficits with the current policy's relative cost excess:
\begin{equation}
  \begin{aligned}
    A_t(f)&={}
    \bigl[\operatorname{CSR}_{\mathcal{E}}(f)
      -\operatorname{CSR}_{\pi_t}(f)\bigr]\\
    &+\bigl[\operatorname{ISR}_{\mathcal{E}}(f)
      -\operatorname{ISR}_{\pi_t}(f)\bigr]\\
    &+\operatorname{clip}\left(
      \frac{\operatorname{SoC}_{\pi_t}(f)
            -\operatorname{SoC}_{\mathcal{E}}(f)}
           {\operatorname{SoC}_{\mathcal{E}}(f)},
      0,\tau_{\mathrm{clip}}
    \right)
  \end{aligned}
  \label{eq:allocation-score}
\end{equation}
Here, $\tau_{\mathrm{clip}}$ prevents an extreme relative-cost gap from
dominating the success terms. Constructing $\mathcal{D}_f$ and adapting a
policy are substantially more expensive than computing diagnostic metrics, so
Evo-MAPF performs them only for generators that pass these checks and satisfy
$A_t(f)\geq\tau_{\mathrm{alloc}}$. This threshold allocates the training
budget to generators that expose sufficient expert-policy mismatch. The
allocation score is not the optimization objective, which is the downstream
validation-set SoC reduction defined below.

\subsection{Stable Policy Adaptation}

Fine-tuning on a newly generated dataset may improve behavior on its scenarios
while degrading capabilities acquired from the original demonstrations or
earlier policy updates. Evo-MAPF regularizes against these two forms of drift
using replay from the original demonstration distribution and
Kullback-Leibler (KL)
regularization toward the current accepted policy. Let
$\mathcal{D}_{\mathrm{base}}$ denote the original demonstration dataset and
$\mathcal{D}_f$ the dataset collected from generator $f$. Each minibatch contains 16 samples from $\mathcal{D}_f$
and 16 replay samples from $\mathcal{D}_{\mathrm{base}}$. The expectations
below use the resulting distribution $q_f$. A frozen copy of the current accepted policy
$\pi_t=\pi_{\theta_t}$ provides a KL reference:
\begin{align}
  \mathcal{L}_t(\theta;f)
  ={} & \mathbb{E}_{(o,a)\sim q_f}
       [-\log\pi_\theta(a\mid o)] \nonumber\\
     +\beta & \mathbb{E}_{o\sim q_f}
       \left[
       D_{\mathrm{KL}}\left(
       \pi_t(\cdot\mid o)\,\|\,\pi_\theta(\cdot\mid o)
       \right)\right]
  \label{eq:incremental-finetuning}
\end{align}
Replay from $\mathcal{D}_{\mathrm{base}}$ maintains expert supervision on the original
training distribution, while the KL term limits action-distribution drift from
the accepted policy. The complete adaptation configuration is reported in the
Appendix.

The interactions induced by different generators can vary in complexity, so
their demonstrations need not produce useful policy updates at the same
training step. Evo-MAPF therefore evaluates intermediate policies on a fixed
validation set $\mathcal{V}$ of MAPF scenarios spanning multiple layout
structures and coordination loads. Its graphs, starts, and goals remain fixed
across generator evaluations and are disjoint from generator-specific training
trajectories; its composition is reported in the Appendix.

At an allocated adaptation attempt $t$, $\pi_t$ denotes the current accepted
policy before training on $\mathcal{D}_f$. Fine-tuning produces intermediate
checkpoints $\{\pi_{t,k}:k\in\mathcal{K}\}$. We write
$\operatorname{SoC}_{\rho}(\mathcal{V})$ for the SoC of policy $\rho$ on the
validation set, where each unfinished agent contributes the episode horizon
(Appendix~E). The validation-selected checkpoint and the resulting downstream
SoC reduction are
\begin{subequations}
\label{eq:validation-selection}
\begin{align}
  \widetilde{\pi}_{t+1}
  &=\argmin_{\rho\in\{\pi_{t,k}:\,k\in\mathcal{K}\}}
  \operatorname{SoC}_{\rho}(\mathcal{V})
  \label{eq:validation-checkpoint}\\
  \Delta_t(f)
  &=
  \operatorname{SoC}_{\pi_t}(\mathcal{V})
  -\operatorname{SoC}_{\widetilde{\pi}_{t+1}}(\mathcal{V})
  \label{eq:validation-soc-reduction}
\end{align}
\end{subequations}
This validation-set SoC reduction is the main optimization objective: a
positive value means that demonstrations from $f$ improve the current policy.
The active policy evolves according to
\begin{equation}
  \pi_{t+1}=
  \begin{cases}
    \widetilde{\pi}_{t+1}
      & \Delta_t(f)>\tau_{\mathrm{update}}\\
    \pi_t & \text{otherwise}
  \end{cases}
  \label{eq:policy-update}
\end{equation}
$\tau_{\mathrm{update}}$ prevents negligible validation changes from replacing
the active policy. Because the reference policy changes after every accepted
update, $\Delta_t(f)$ is policy-dependent rather than a stationary property of
the generated graphs.
The Appendix reports ablations of batch composition, optimizer reset, KL
regularization, parameter freezing, and validation-based checkpoint selection.

\begin{figure*}[t]
\centering
\includegraphics[width=\textwidth]{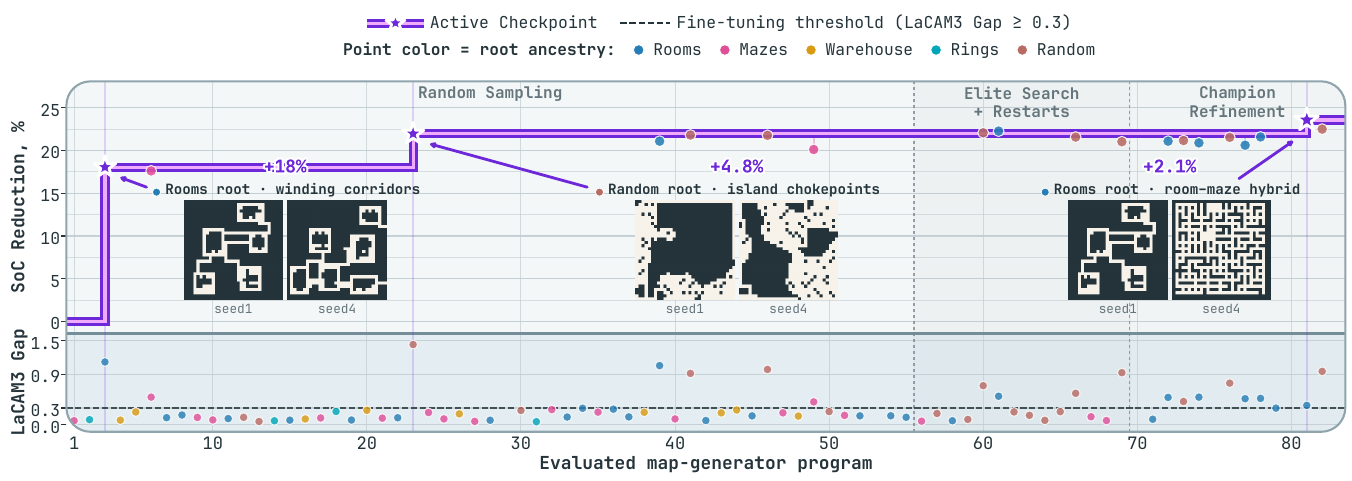}
\caption{Evolution of generator programs and the active policy. Each point
represents one evaluated program. The lower panel shows the expert-policy
allocation score $A_t(f)$; programs above the threshold receive fine-tuning on
expert data. The upper panel reports validation-set SoC reductions, and the
purple step curve traces accepted policy updates. Colors identify generator
lineages, thumbnails show sampled layouts, and shaded regions denote sampling
regimes.}
\label{fig:evolution-trajectory}
\end{figure*}

\subsection{LLM-Guided Generator Evolution}

Computing $\Delta_t(f)$ is expensive, non-differentiable with respect to
generator code, and policy-dependent. Evo-MAPF therefore uses an LLM as a
search operator over executable generator code
\citep{alphaevolve2025,gigaevo2025,evox2026}.

\paragraph{Archive and Code Mutation.}
The archive stores evaluated candidates with their code, diagnostics,
provenance, and adaptation outcomes. A search policy selects a parent and
context generators, and the mutation LLM edits the parent's source code.
When adaptation is allocated, $\Delta_t(f)$ becomes the candidate's final
archive score; earlier diagnostics remain available to subsequent mutations.

\paragraph{Semantic Evolution Memory.}
A candidate produces heterogeneous evidence across code execution, map
diagnostics, expert and policy rollouts, and fine-tuning. Following GigaEvo
\citep{gigaevo2025}, Evo-MAPF compresses this evidence for future generation
through \emph{Semantic Evolution Memory}, which neither computes fitness nor
modifies measured outcomes.

\emph{Candidate Reflection} receives the newly evaluated candidate's Python
source and available numerical metrics, together with any evaluator artifacts
or execution errors. It produces a candidate-local diagnosis.
\emph{Lineage Reflection} instead receives parent and child code, their
difference, and the corresponding metrics and deltas, producing a
transition-local lesson about changes that plausibly accompanied improvement
or regression. Both summaries are stored with the child and reused in later
mutation prompts, where they prioritize source mechanisms and possible code
changes. MAPF evaluation continues to supply all numerical measurements and
scores.

\paragraph{Adaptive Sampling.}
MAP-Elites archives retain diverse, high-performing programs, but fixed
insertion and sampling policies can stagnate or overexploit established
lineages \citep{mouret2015mapelites,openevolve2025,gigaevo2025}.

Evo-MAPF retains EvoX meta-search to adapt this search behavior
\citep{evox2026}. When measured progress stagnates, an LLM uses population
statistics and the recent search trace to synthesize a replacement
archive-and-sampling implementation, shifting the balance between refining
strong lineages and exploring under-sampled generators. Semantic Evolution
Memory changes how evaluation evidence is represented, whereas meta-search
changes which evolutionary history is used to propose the next candidate.

\section{Experimental Evaluation}
\label{sec:experiments}

We evaluate Evo-MAPF in two stages. We first examine how LLM-guided evolution
discovers procedural generators whose demonstrations produce useful policy
updates. We then evaluate whether the resulting policy improves performance
across diverse MAPF scenarios and agent populations.

\subsection{Experimental Setup}

We instantiate Evo-MAPF with LaCAM3 \citep{lacam32024} as the expert and the
pretrained 800k-iteration LC-MAPF policy as the starting decentralized solver
\citep{lcmpaf2026}. All generator-specific demonstrations contain 32 agents.
The fixed validation set comprises cropped MovingAI city maps and multiple
warehouse layouts. Demonstrations, validation scenarios, and test scenarios
are disjoint; test scenarios never inform evolution, fine-tuning, or model
selection. Evolution evaluates 84 programs and allocates 19 adaptations,
requiring approximately
380 H100 GPU-hours; the LLM calls cost approximately
US\$40 using Claude Opus 4.8. Complete details are reported in the Appendix.

For final evaluation, we use six map families: sparse maze, empty room, dense
maze, dense room, dense warehouse, and the MovingAI \texttt{ost003d} game map
\citep{sturtevant2012movingai}. The protocol contains 35 combinations of map
family and agent count with 32 fixed scenarios each, yielding 1,120 scenarios
per method. We rerun every method on identical maps, starts, goals, and
horizons (Appendix~F). Appendix~G also reports results on Sparse Warehouse and the MovingAI
Berlin, Paris, and \texttt{lak303d} maps. LaCAM3 receives 30 seconds per scenario. The
learned comparators are MAGAT+ with pairwise graph attention, H-MAGAT with
hypergraph attention, MAPF-GPT-DDG with active expert-data fine-tuning, and the
multi-round latent-communication LC-MAPF policy from which Evo-MAPF is obtained
\citep{magat2021,hmagat2026,mapfgptddg2025}.

\begin{figure*}[t!]
\centering
\includegraphics[width=\textwidth]{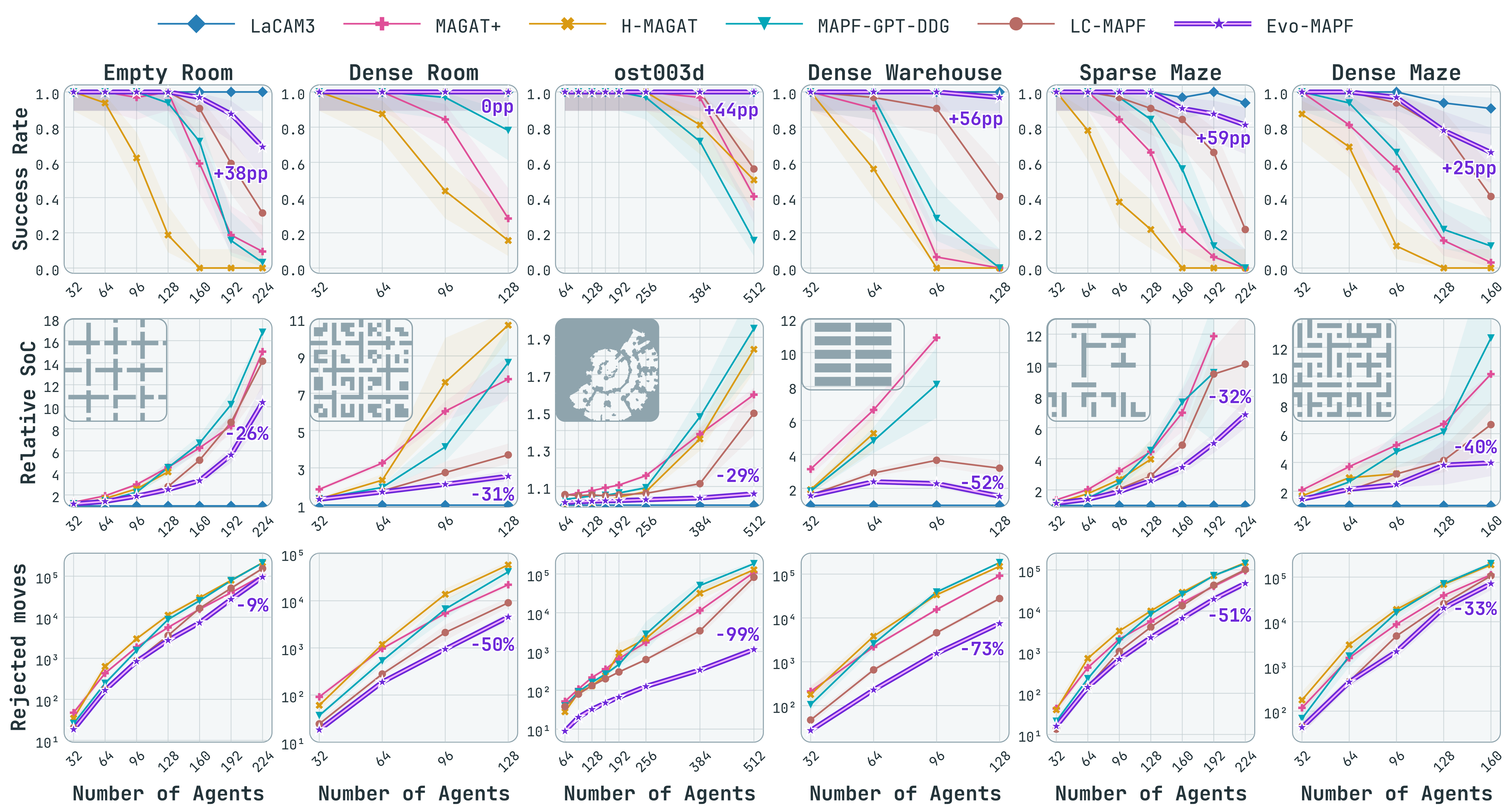}
\caption{Generalization of Evo-MAPF over 1,120 test scenarios per method. All methods use the same maps, starts, goals, and horizons. We report
complete success rate (CSR) and sum-of-costs (SoC) relative to LaCAM3.
Relative SoC covers only scenarios that both the method and LaCAM3 solve, so
the subset can differ by method. The bottom row shows the mean number of moves rejected per scenario because of another agent or an obstacle, including in unfinished scenarios. Purple labels in this row compare Evo-MAPF with the best other learned policy at each panel’s rightmost point. Shaded bands show 95\% confidence intervals.}
\label{fig:test-results}
\end{figure*}

Our primary comparison uses direct POGEMA execution
\citep{skrynnik2025pogema} without CS-PIBT
\citep{veerapaneni2024improving}. POGEMA rejects conflicting move proposals as
waits, exposing both native conflict behavior and recovery after the delay.
CS-PIBT instead centrally converts policy preferences into a collision-free
joint action, evaluating a policy together with a postprocessor.
Figure~\ref{fig:test-results} shows direct execution. Table~\ref{tab:policy-soc}
compares costs with and without CS-PIBT.

\subsection{Discovering Useful Training Distributions}

Figure~\ref{fig:evolution-trajectory} traces how generator evolution changes
the active MAPF policy. At the left of the figure, the active policy is the
pretrained LC-MAPF model and its cumulative validation-set SoC reduction is
zero. Fine-tuning on demonstrations from an early corridor-rich generator
produces the first accepted update and lowers validation SoC. The selected
checkpoint then becomes the active policy, so every later generator is
evaluated against an already improved solver rather than a fixed baseline.

A later island-and-chokepoint distribution produces another accepted update.
After a prolonged plateau, the search changes from random sampling to elite
search with restarts and then champion refinement; a room-maze hybrid yields
the final update in this later phase. Across the three accepted updates,
active-policy validation SoC decreases from 11,665.1 to 8,917.4, a cumulative
improvement of 23.6\%. The paired samples shown for each highlighted generator
illustrate that one program produces a stochastic family of related scenarios
rather than a single memorized layout.

The two signals in Figure~\ref{fig:evolution-trajectory} serve different
purposes. The expert-policy allocation score $A_t(f)$ identifies generators
that expose behavior the current policy does not reproduce and determines
whether fine-tuning is performed. The downstream validation-set reduction
$\Delta_t(f)$ instead determines whether the resulting policy is retained.
Several generators expose a substantial expert-policy gap without producing a
retained update, showing why expert-policy mismatch is useful for screening but
does not by itself measure the learning value of a training distribution.

\subsection{Performance Across MAPF Scenarios}

Evo-MAPF solves more scenarios than LC-MAPF as teams grow (Figure~\ref{fig:test-results}). For example, with 224 agents on Sparse Maze,
Evo-MAPF improves the complete success rate over LC-MAPF by 59.4 percentage
points. On \texttt{ost003d} with 512 agents, beyond the range used for
validation, Evo-MAPF solves all 32 scenarios compared to 18 for LC-MAPF,
a gain of 43.8 points.  



Evo-MAPF achieves or ties the highest CSR among the learned policies in every setting. On Dense Warehouse with 128 agents, Evo-MAPF solves 31 of 32 scenarios and LC-MAPF solves 13. MAGAT+, H-MAGAT, and MAPF-GPT-DDG solve none. Across all 1,120 scenarios, Evo-MAPF solves 95.7\%, compared with 86.8\% for LC-MAPF, 71.8\% for MAPF-GPT-DDG, 67.6\% for MAGAT+, and 51.9\% for H-MAGAT. The centralized planner LaCAM3 solves 99.3\%.


Figure~\ref{fig:test-results} also compares the cost of each policy's solutions with LaCAM3. In 31 settings, LC-MAPF and Evo-MAPF each solve at least 16 of the 32 scenarios jointly with LaCAM3. Averaged across those settings, Relative SoC falls from 2.59 for LC-MAPF to 2.04 for Evo-MAPF, a 21.1\% reduction. On Dense Warehouse with 128 agents, the reduction reaches 52\% on each policy's solved scenarios and 51\% on the 13 that both solve. Evo-MAPF has the lowest observed mean Relative SoC among the learned policies with solutions in 26 of the 35 settings.


Evo-MAPF also has the fewest rejected moves per scenario in 34 of the 35 test settings (Figure~\ref{fig:test-results}, bottom row). The difference is especially clear on \texttt{ost003d} with 512 agents, where Evo-MAPF averages 99\% fewer rejected moves than LC-MAPF. Across all 1,120 test scenarios, the mean falls from 18,783 for LC-MAPF to 9,155 for Evo-MAPF, a 51.3\% reduction.

\begin{table}[ht]
\centering
\footnotesize
\begin{tabular*}{\columnwidth}{@{\extracolsep{\fill}}lrr@{}}
\toprule
\textbf{Policy} & \textbf{Direct SoC} $\downarrow$ &
\textbf{SoC with CS-PIBT} $\downarrow$ \\
\midrule
MAGAT+       & 59,286 & 28,972 \\
H-MAGAT      & 60,784 & 15,320 \\
MAPF-GPT-DDG & 64,428 & 17,018 \\
LC-MAPF      & 44,935 & 16,384 \\
Evo-MAPF     & \textbf{31,113} & \textbf{15,216} \\
\bottomrule
\end{tabular*}
\caption{Mean sum of costs over the 1,120 test scenarios in
Figure~\ref{fig:test-results}. Each unfinished agent contributes the episode
horizon to the cost. Bold marks the lowest observed mean in each column.}
\label{tab:policy-soc}
\end{table}

We also tested all five policies with CS-PIBT~\citep{veerapaneni2024improving}, which resolves conflicts
between the agents' proposed moves before they act. Every policy had a lower
mean SoC with the shield (Table~\ref{tab:policy-soc}). Evo-MAPF's mean SoC
was 7.1\% lower than LC-MAPF's with shielding and 30.8\% lower without it.
Appendix~H reports results by map.

We conducted two ablation experiments to test whether extra fine-tuning alone
could explain these gains and whether generator evolution could also improve a
policy with a different communication architecture. In the first experiment, we fine-tuned
LC-MAPF on expert demonstrations from predefined random, maze, and warehouse
generators. Validation cost fell, but the share of held-out scenarios solved
dropped from 86.8\% before fine-tuning to 83.3\% afterward. With evolved
generators, the policy solved 95.7\% of the same scenarios and had a lower
mean SoC than the control in all six map families (Appendix~I).

In the second experiment, we evolved generators for MAGAT+ and fine-tuned the
policy on expert demonstrations from the scenarios they produced (Appendix~G).

\section{Related Work}

\paragraph{Learnable MAPF and Training Scenarios.}
PRIMAL and PRIMAL2 combine reinforcement and imitation learning, while DCC and
SCRIMP introduce learned communication for partially observed agents
\citep{sartoretti2019primal,primal22020,dcc2021,scrimp2023}. MAGAT and H-MAGAT
use graph and hypergraph attention, LC-MAPF performs multi-round communication
within a transformer policy, and Learn to Follow and LaGAT combine learned
policies with planning or search
\citep{magat2021,hmagat2026,lcmpaf2026,learnfollow2023,lagat2025}. MAPF-GPT
scales expert imitation, whereas MAPF-GPT-DDG adds corrective fine-tuning
\citep{mapfgpt2024,mapfgptddg2025}. Across these architectural and training
advances, the procedural sources of supervision remain prescribed: prior work
primarily trains on fixed combinations of random, maze, house, or
deployment-specific scenarios. Evo-MAPF instead searches for procedural
generator distributions according to their downstream training utility.

\paragraph{Curriculum and Environment Design.}
CACTUS and PARCEL adapt start-goal distance or the spatial extent of
coordination within prescribed maps, whereas VAULT searches a latent map model
learned from an existing corpus
\citep{cactus2024,parcel2026,vault2025}. More broadly, PAIRED optimizes
environments through policy regret, DiCoDe co-optimizes configurations and
multi-agent reinforcement-learning policies with diffusion, and Dreaming in Code uses
foundation models to synthesize executable Craftax environments
\citep{paired2020,dicode2025,dreamingincode2026}.

Eurekaverse synthesizes executable environments for robot skill curricula, and
ACCEL evolves levels using policy regret \citep{liang2025eurekaverse,parkerholder2022accel}.
In MAPF, \citet{zhang2023warehouse} optimize warehouse layouts for throughput,
and QD-MAPPER generates diverse maps for evaluating solvers \citep{qian2026qdmapper}.
Evo-MAPF searches reusable generator code and scores it through the validation
gains its expert demonstrations produce after policy fine-tuning.

\paragraph{LLM-Based Program Evolution.}
FunSearch and AlphaEvolve established evaluator-guided search over generated
programs \citep{funsearch2024,alphaevolve2025}. OpenEvolve propagates evaluator
artifacts and feedback into later prompts, while ShinkaEvolve maintains a
periodic population-level meta-scratchpad
\citep{openevolve2025,shinkaevolve2025}. GigaEvo records candidate and
parent-child summaries, and EvoX adapts which archived programs provide parents
and context \citep{gigaevo2025,evox2026}. Evo-MAPF combines candidate-local and
transition-local reflection with EvoX adaptive sampling while retaining
downstream MAPF performance as the optimization objective. The Appendix
provides a more detailed comparison of training distributions, environment
design objectives, and evolutionary feedback mechanisms.

\section{Discussion and Conclusion}

Evo-MAPF demonstrates that training scenarios can themselves be discovered as
a source of improvement for learnable MAPF. Instead of modifying the policy
architecture, our framework searches over executable procedural generators and
uses their scenarios to construct expert demonstrations for policy adaptation.
Applied to LC-MAPF, this process increases completion while reducing solution
cost and conflicting action proposals. Although every generator-specific
dataset contains 32 agents, the gains persist on test scenarios with up to 512
agents and across multiple map families, showing that the discovered training
distributions provide useful coordination supervision beyond the population
sizes and specific scenarios encountered during fine-tuning.

The framework does not require useful interaction patterns to be specified in
advance. Each generator produces a distribution of graphs that induces a
different mixture and frequency of multi-agent situations in expert
trajectories. LLM mutations alter the generator code, while downstream policy
performance determines which resulting training distributions are useful. The
evolutionary trajectory illustrates why this criterion matters: a large
expert-policy mismatch can expose behavior that the current policy does not
reproduce, but only a subset of these generators yield useful policy updates.
Evo-MAPF therefore discovers scenarios not because they resemble a predefined
family or maximize difficulty, but because their demonstrations improve the
target policy.

The additional MAGAT+ experiment in Appendix~G examines the framework on a
second policy architecture. Further architectures and communication mechanisms
would extend this assessment beyond the two policies studied here.
Evo-MAPF adapts a pretrained policy, making the search computationally
practical. Training from scratch on evolved scenario distributions would
instead reveal how scenario discovery shapes representation and coordination
learning throughout training. We currently evolve map layouts
but use a fixed rule to assign starts and goals. On the same warehouse map,
for example, one assignment might send agents down separate aisles, while
another brings them all to the same intersection. Evolving the assignment
rule and the number of agents could help identify which traffic patterns
are most useful for training.

\bibliography{references}

\clearpage
\newcommand{\socrel}[2]{#1{\color{red!65!black}\raisebox{0.15ex}{\tiny\,+#2\%}}}
\newcommand{\socbase}[1]{\textbf{#1}{\color{gray}\raisebox{0.15ex}{\tiny\,0.0\%}}}

\setcounter{dbltopnumber}{1}
\raggedbottom
  \setcounter{figure}{0}
  \setcounter{table}{0}
  \setcounter{equation}{0}
  \setcounter{section}{0}
  \setcounter{footnote}{0}
  \twocolumn[{%
    \centering
    {\LARGE\bfseries Learning Where to Learn: Technical Appendix\par}
    \vspace{1.5em}
  }]

\section*{Appendix Contents}
\begin{center}
\renewcommand{\arraystretch}{1.18}
\begin{tabularx}{\columnwidth}{@{}lX@{}}
\toprule
\textbf{Section} & \textbf{Contents} \\
\midrule
Appendix A & Procedural generator programs and source-level evolution \\
\midrule
Appendix B & Evolutionary search, adaptive sampling, and search genealogy \\
\midrule
Appendix C & Candidate Reflection, Lineage Reflection, and semantic memory \\
\midrule
Appendix D & Generator diagnostics and expert-trajectory construction \\
\midrule
Appendix E & Stable policy adaptation and validation \\
\midrule
Appendix F & Test scenarios, execution protocol, and metrics \\
\midrule
Appendix G & Direct-execution results, Relative-SoC coverage, and MAGAT+ application \\
\midrule
Appendix H & Evaluation with CS-PIBT shielding \\
\midrule
Appendix I & Conventional-data fine-tuning control and held-out evaluation \\
\midrule
Appendix J & Discovered generator dataset and exploratory statistics \\
\midrule
Appendix K & Extended related work \\
\bottomrule
\end{tabularx}
\end{center}

\appendix

\section{Appendix A: Procedural Generator Programs}
\label{sec:appendix-generators}

\subsection{Program Interface}

Each evolutionary individual is the Python source code of a procedural MAPF
generator. It implements
\texttt{generate\_map(seed, width, height, **kwargs)} and returns a rectangular grid
using ``\texttt{.}'' for free cells and ``\texttt{\#}'' for obstacles.
The evaluator supplies \texttt{width} and \texttt{height} by keyword, while
\texttt{**kwargs} permits compatible optional arguments.
The grid induces a graph through four-neighbor adjacency between free cells.
Repeated calls sample a family of related graphs; the generator does not encode
one fixed map.
Starts, goals, and agent counts are sampled separately by the scenario builder,
so the program controls graph structure without encoding a particular MAPF
instance.

The search archive covers several broad construction strategies: partitioned
rooms and districts, mazes and tunnels, shelf-like warehouse lattices,
rings and river crossings, and organic or noise-based regions. These labels
describe the ancestry of a program, not a fixed output class. Evolution can
change local geometric parameters, replace construction routines, or add a
new topology branch to an existing generator.

\begin{figure}[!t]
\centering
\setlength{\tabcolsep}{1pt}
\begin{tabular}{ccc}
\textbf{Rooms} & \textbf{Organic} & \textbf{Mixed} \\
\includegraphics[width=0.285\columnwidth]{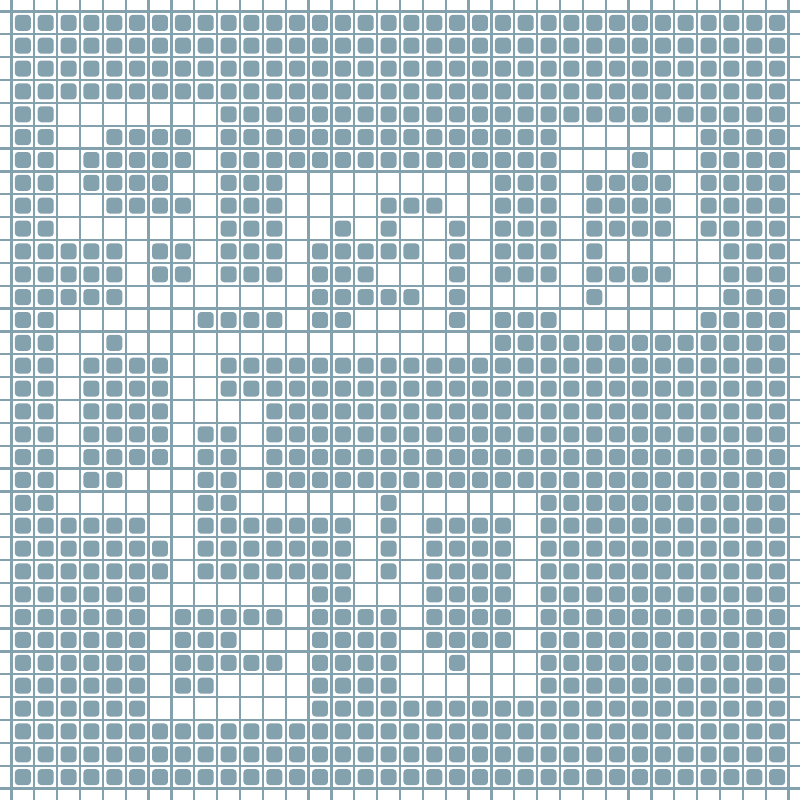} &
\includegraphics[width=0.285\columnwidth]{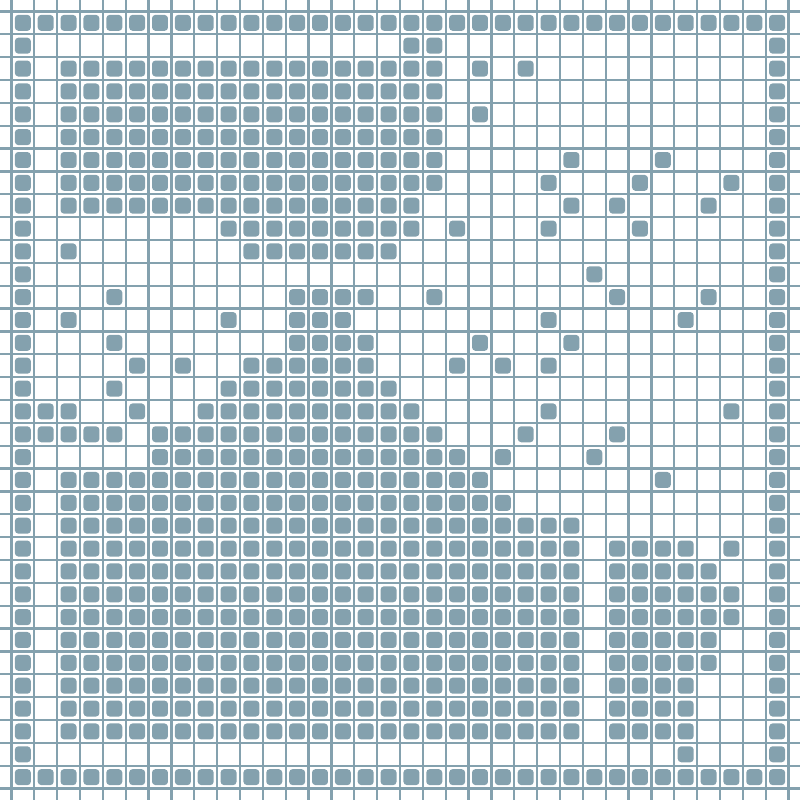} &
\includegraphics[width=0.285\columnwidth]{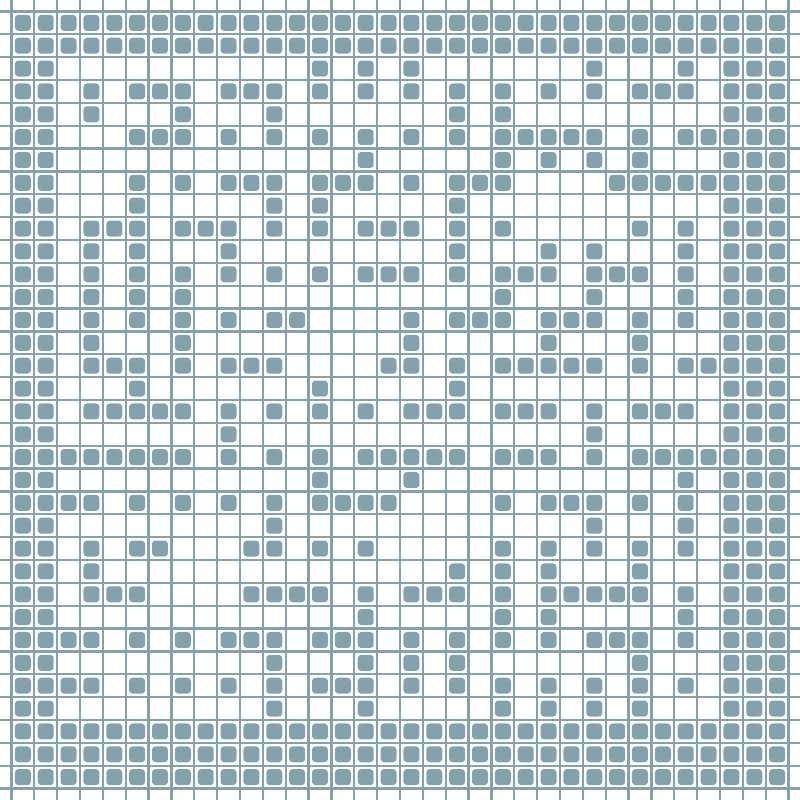} \\
{\scriptsize seed 0} & {\scriptsize seed 0} & {\scriptsize seed 0} \\
\includegraphics[width=0.285\columnwidth]{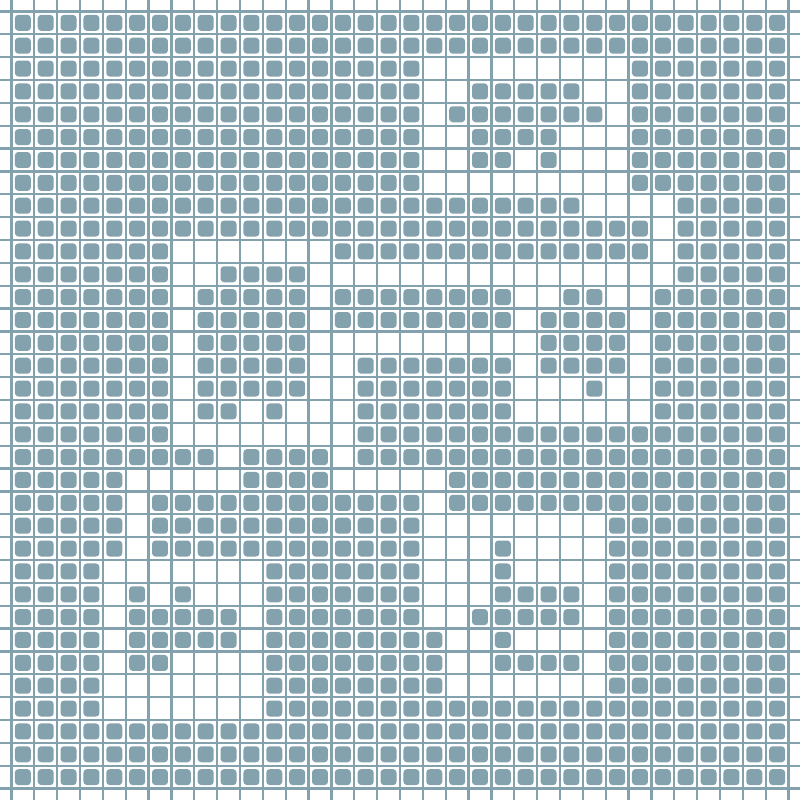} &
\includegraphics[width=0.285\columnwidth]{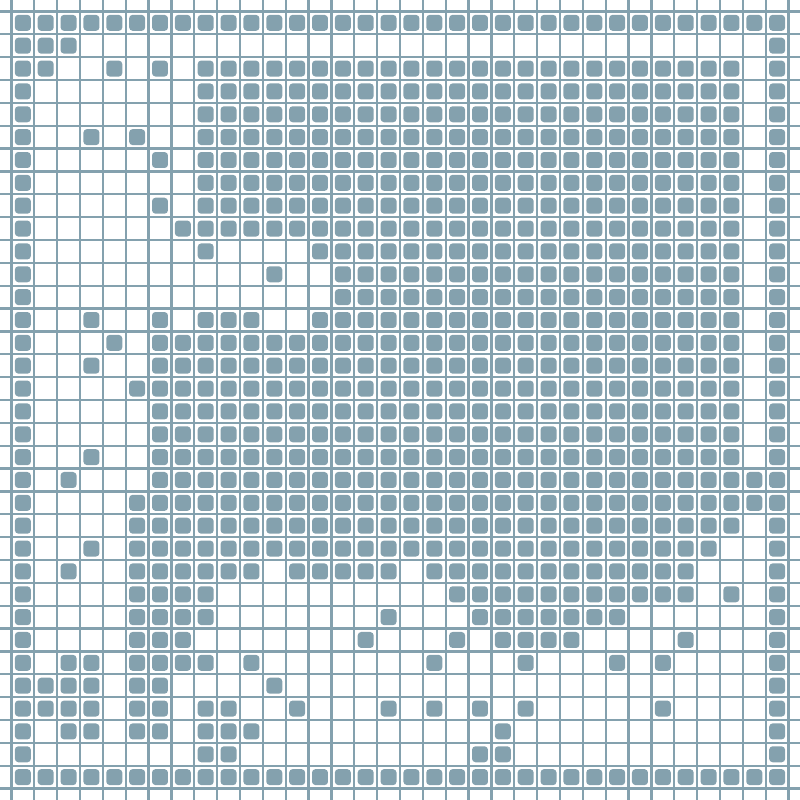} &
\includegraphics[width=0.285\columnwidth]{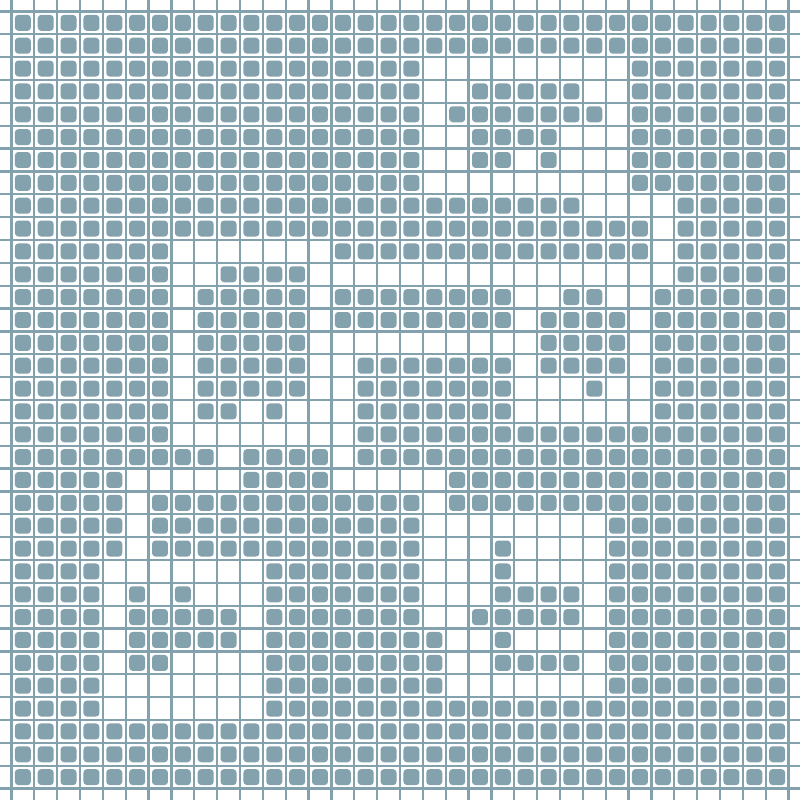} \\
{\scriptsize seed 1} & {\scriptsize seed 1} & {\scriptsize seed 1}
\end{tabular}
\caption{Two samples from each of three procedural generator programs produced
by the evolutionary search. Columns show distinct evolved programs and rows
correspond to seeds 0 and 1. Dark cells are obstacles and light cells are free
space.}
\label{fig:appendix-generator-gallery}
\end{figure}

Figure~\ref{fig:appendix-generator-gallery} illustrates the level at which
evolution operates. Evolution discovered the generator programs and the
distributions from which the displayed layouts are sampled. The layouts
themselves were not specified as target maps.
Each program preserves a recognizable construction principle while varying
openings, partitions, local obstacles, and passage geometry across samples.
This allows one source-level mutation to alter a distribution of coordination
problems.

\begin{figure*}[t]
\centering
\includegraphics[width=\textwidth]{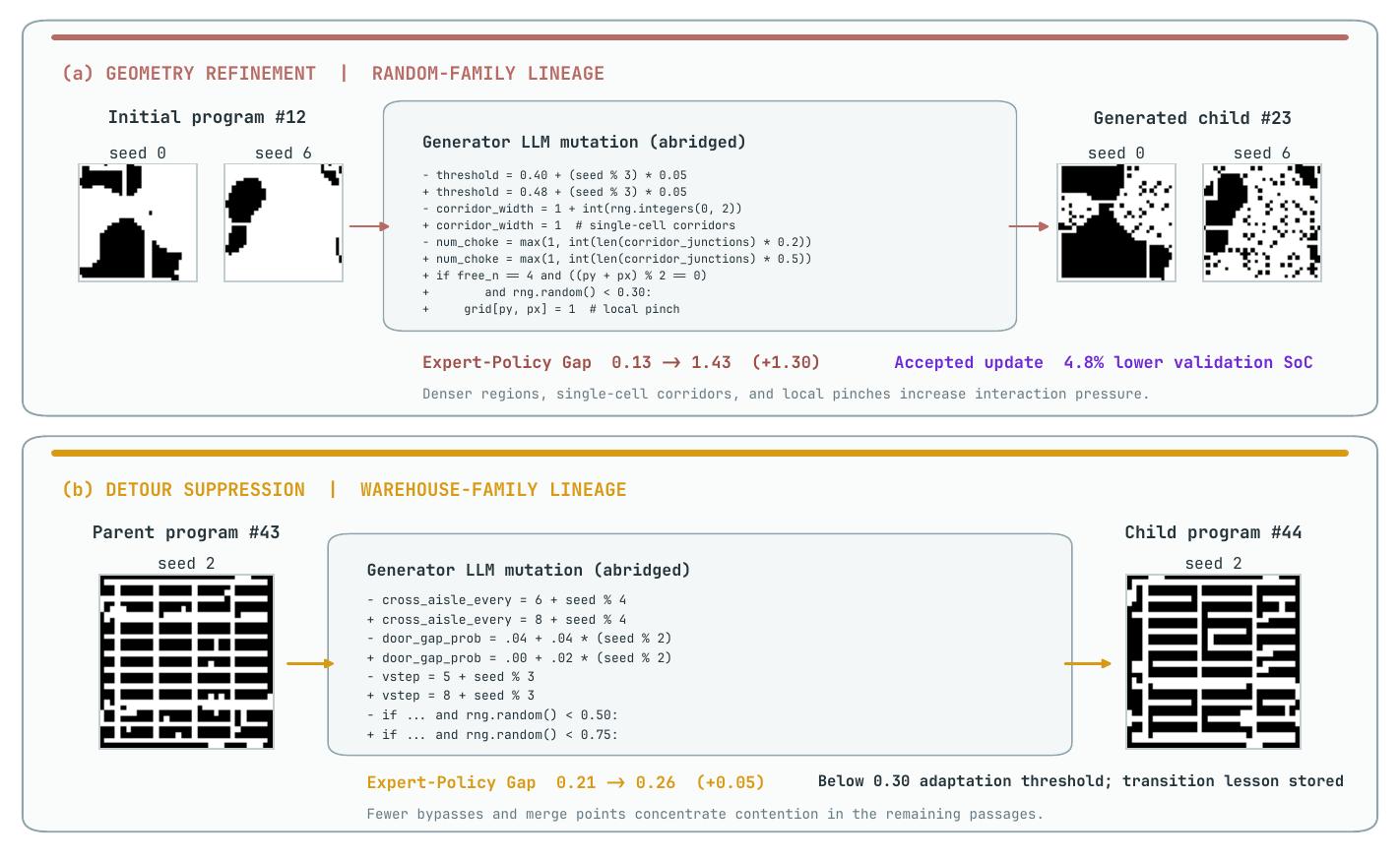}
\caption{Two direct parent-child program mutations. Center panels show
abridged Python-source changes, and matched seeds show the resulting graph
distributions. Panel (a) yields an accepted policy update; panel (b) improves
the Expert-Policy Gap without triggering policy adaptation.}
\label{fig:appendix-generator-evolution}
\end{figure*}

\subsection{Examples of Source-Level Evolution}

Figure~\ref{fig:appendix-generator-evolution} traces two direct
parent-child transitions. The displayed diffs isolate the changed source
lines, and the matched-seed maps are direct outputs of the corresponding
Python programs. Map samples illustrate the source changes, while diagnostics
over sampled scenarios determine whether a program supplies useful evidence
or training data.

\subsubsection{Geometry Refinement and an Accepted Policy Update}

In Figure~\ref{fig:appendix-generator-evolution}(a), program \#23 descends from
random-family program \#12. The mutation raises the threshold used by the
noise-based obstacle process, fixes corridor width to one cell, increases the
fraction of corridor junctions selected as chokepoints, and introduces
checkerboard-selected local pinches. Matched seeds show that the child retains
the parent's organic construction principle but samples denser graphs with
narrower passages and more local conflict points. Its Expert-Policy Gap rises
from 0.13 to 1.43. After expert trajectories are collected from the child,
fine-tuning on those trajectories yields a policy whose validation SoC is
4.8\% lower than that of the active policy; the fine-tuned policy is therefore
accepted.

\subsubsection{Detour Suppression and a Transition Lesson}

Figure~\ref{fig:appendix-generator-evolution}(b) shows a different outcome.
Program \#44 increases the spacing between full-width cross-aisles and vertical
passages, reduces the probability of gaps in shelf segments, and applies local
pinches more frequently. These source changes remove alternate routes and
concentrate traffic at fewer intersections while preserving the
warehouse-family structure. The Expert-Policy Gap increases from 0.21 to 0.26,
an absolute increase of 0.05, but remains below the 0.30 adaptation threshold.
The measured transition is retained in the evolutionary history and
interpreted by Lineage Reflection as evidence for later mutations.

\section{Appendix B: Evolutionary Search}
\label{sec:appendix-search}

\subsection{Search Process}

The search uses the EvoX sequential loop \citep{evox2026}. After sampling a
parent and context programs from the archive, it calls the generator LLM to
mutate the parent's Python source. The resulting program is executed to sample
graphs and MAPF scenarios, which are evaluated for structural properties,
expert behavior, current-policy behavior, and the Expert-Policy Gap. When the
gap crosses $\tau_{\mathrm{alloc}}$, the evaluator collects expert
trajectories, adapts the policy, and measures validation SoC reduction.

After evaluation, GigaEvo-inspired reflection calls attach compact
candidate-local and transition-local summaries to the evaluated program
\citep{gigaevo2025}. The program, its raw measurements, evaluator artifacts,
and reflection records are then committed to the evolutionary history.

For a later mutation, the generator LLM receives the MAPF generator contract,
the parent and context-program source code, their metric records and evaluator
feedback, and any available reflection summaries. The summaries complement
the measured evidence by highlighting observations that may be useful for the
next source change. The output must be executable code satisfying the same
interface. Invalid code receives an execution error as feedback and cannot
modify the active MAPF policy.

Generator mutation, reflection, and adaptive sampling use Claude Opus 4.8 at
temperature 0.7. In the reported results, five generated programs led to lower
validation SoC after fine-tuning. Three of these reductions exceeded the
policy-update margin and were incorporated into the active policy, reducing
validation SoC from 11,665.114 to 8,917.420, a cumulative reduction of 23.6\%.
Policy adaptation accounts for approximately 380 H100 GPU-hours;
language-model calls cost approximately US\$40.

\subsection{Adaptive Sampling and Genealogy}

The sampling strategy is itself adapted using the EvoX meta-search loop.
When recent search progress stagnates, a meta-level LLM receives the archive
interface, recent search statistics, and the generator-evaluation contract,
then synthesizes a replacement program for archive insertion and parent/context
sampling. This program can shift the exploration-exploitation balance, for
example by increasing the probability of underexplored lineages or focusing
on descendants of generators that produced useful policy updates. Meta-search
therefore changes which programs are sampled; it does not alter evaluator
metrics or policy-update decisions.

\begin{figure}[!t]
\centering
\includegraphics[width=\columnwidth]{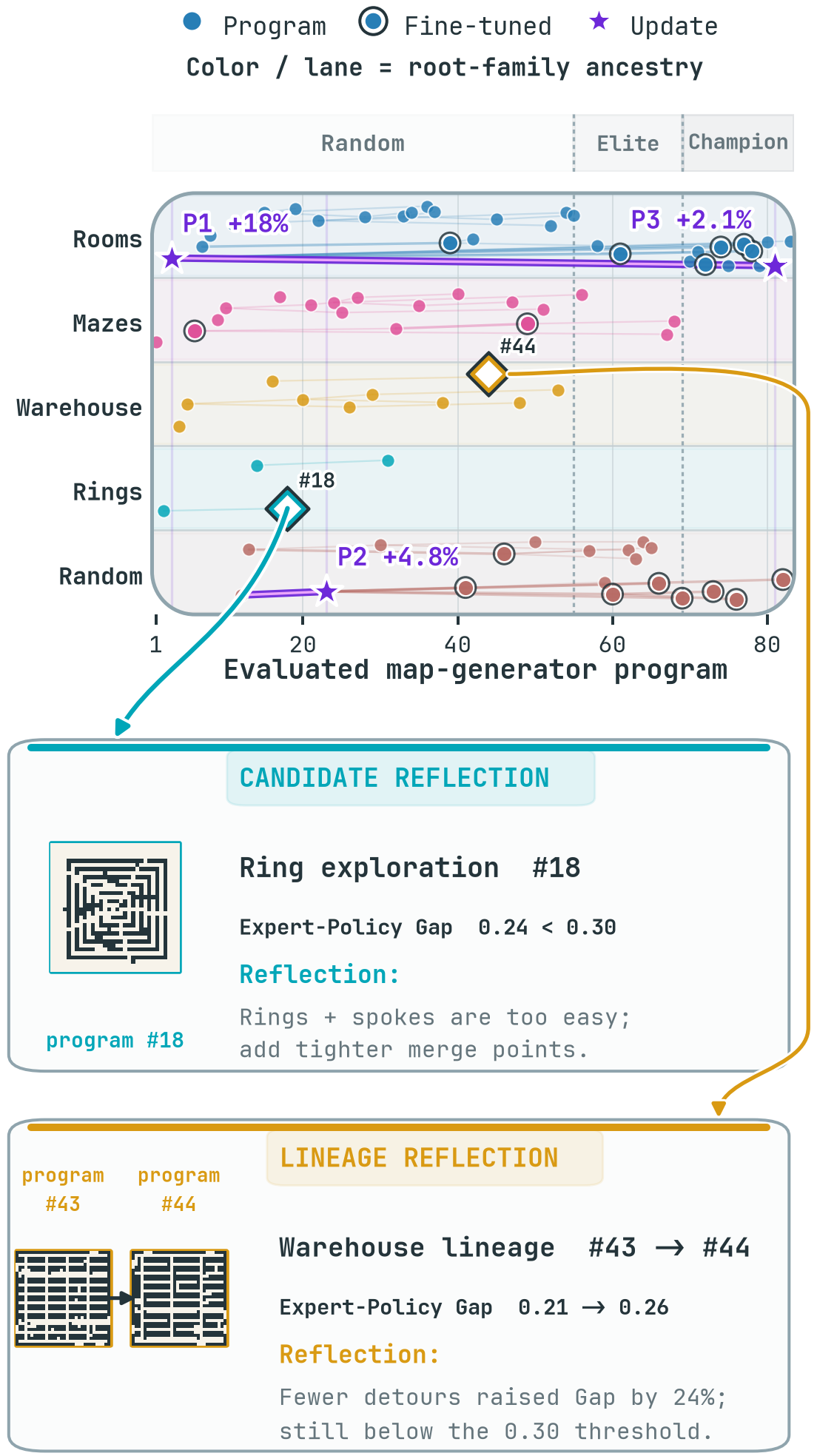}
\caption{Evolution genealogy with examples of stored semantic memory. Colors
and horizontal lanes denote root-family ancestry, edges connect parent and
child programs, outlined nodes undergo policy adaptation, and stars mark
accepted policy updates. The callouts connect program \#18 to its
candidate-local summary and transition \#43 to \#44 to its lineage-local
summary.}
\label{fig:appendix-genealogy}
\end{figure}

Figure~\ref{fig:appendix-genealogy} shows how these choices shape the archive.
The phase labels denote the active parent and context sampling strategy, not a
generator family. During \emph{Random}, the default sampler explores the
archive broadly and obtains accepted policy updates from the rooms and random
lineages. When validation SoC stagnates, EvoX generates \emph{Elite}, an
exploit-the-top strategy with anti-stagnation labels. The resulting evaluations
concentrate on random-family descendants, as shown by the dense sequence of
nodes in the Random lane. Several of these programs trigger fine-tuning, but
none reduces validation SoC enough to update the active policy, so the best
score remains unchanged.

Continued stagnation invokes meta-search again and produces \emph{Champion}, a
champion-focused refinement strategy. Evaluations then shift toward
room-family descendants, many of which trigger fine-tuning. A later rooms
generator yields the final accepted policy update. The trajectory therefore
shows how EvoX reallocates search and fine-tuning effort across generator
lineages while measured validation SoC continues to determine policy updates.
The candidate-local and transition-local records shown in the callouts are
described next.

\begin{figure*}[t]
\centering
\includegraphics[width=\textwidth]{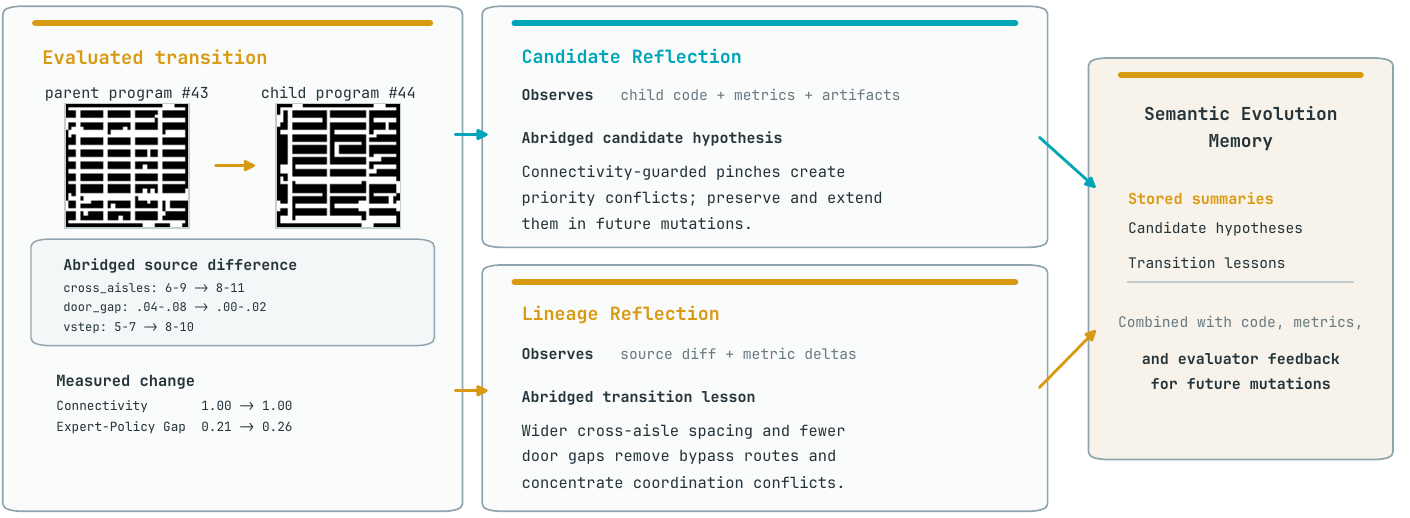}
\caption{Semantic memory for the evaluated warehouse-generator transition from
program \#43 to program \#44. The panels show one abridged item from the stored
Candidate Reflection and Lineage Reflection outputs. Candidate Reflection
analyzes the child code and measurements; Lineage Reflection also compares the
parent-child source difference and metric deltas. The summaries are stored with
the evolutionary history and supplied as context to later mutations.}
\label{fig:appendix-semantic-memory}
\end{figure*}

\section{Appendix C: Semantic Evolution Memory}
\label{sec:appendix-memory}

An evaluated generator produces heterogeneous evidence: source code, sampled
graphs, structural and behavioral diagnostics, training outcomes, and errors.
Although the mutation prompt retains the source code, metric records, and
evaluator feedback, repeatedly interpreting these materials can obscure the
relationships most useful for the next source change. Following GigaEvo
\citep{gigaevo2025}, Semantic Evolution Memory adds two complementary
structured summaries to this evidence. Each reflection call returns a list of
at most five hypotheses or recommendations, stored with the corresponding
generator record.

\paragraph{Candidate Reflection.}
After a program is evaluated, Candidate Reflection observes its complete
Python source together with sampled structural metrics, expert and policy
metrics, adaptation outcomes when available, and execution failures. It
produces candidate-local hypotheses about which source mechanisms are
associated with the observed behavior and recommends what a later mutation
could preserve, remove, or vary.

\paragraph{Lineage Reflection.}
After the parent-child relation is known, Lineage Reflection compares both
programs, their code difference, their metrics, and metric deltas. A stored
parent identifier is not sufficient: the reflection explicitly interprets a
particular source change together with the corresponding evaluation change.
The resulting transition-local recommendations are stored with the child.

Semantic memory and EvoX operate at complementary levels
\citep{gigaevo2025,evox2026}. Candidate and Lineage Reflection organize the
evidence available for individual code mutations. EvoX changes which parent
and context programs provide that evidence, allowing the meta-search loop to
shift between refining promising lineages and exploring under-sampled ones.

Figure~\ref{fig:appendix-semantic-memory} uses reflection records from the
evaluated transition between warehouse programs \#43 and \#44. Candidate
Reflection examines program \#44 in isolation and highlights its
connectivity-preserving pinch logic as a mechanism associated with priority
conflicts. Lineage Reflection additionally observes that the mutation widens
cross-aisle spacing and reduces the probability of door gaps. It associates
the resulting scarcity of bypass routes with the measured Expert-Policy Gap
increase from 0.21 to 0.26 while connectivity remains 1.00. The figure shows
one abridged item from each reflection list. These records give later mutation
calls targeted context about mechanisms worth preserving or varying; program
selection and policy updates continue to use the measured evaluation results.

The generator, reflection, and adaptive-sampling prompts specify these input
contracts and require structured reflection outputs.

\section{Appendix D: Generator Evaluation and Dataset Construction}
\label{sec:appendix-generator-evaluation}

\subsection{Structural and Behavioral Diagnostics}

Before any policy adaptation, the evaluator checks execution, grid dimensions,
rectangularity, and the output alphabet. It then samples 20 graphs at each
square size in $\{24,26,28,30,32\}$, giving 100 diagnostic graphs per program.

\begin{figure}[t]
\centering
\includegraphics[width=\columnwidth]{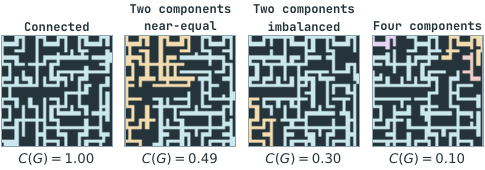}
\caption{Connectivity diagnostics for four samples from one evolved
procedural generator. Colors distinguish four-neighbor connected components
of free space, while dark cells are obstacles. The two middle samples each have
two components: the near-equal split yields $C(G)=0.49$, whereas a much smaller
second component lowers the score to $0.30$. Additional fragmentation lowers
it further. The generator-level diagnostic $C(f)$ averages this quantity over
sampled graphs.}
\label{fig:appendix-connectivity}
\end{figure}

For a graph $G=(V,E)$ with connected components
$V_1,\ldots,V_{r(G)}$, define the map-level and generator-level connectivity
diagnostics as
\begin{align}
C(G)
&=
\left(\prod_{j=1}^{r(G)}
\frac{|V_j|}{|V|}
\right)^{1/r(G)}
\label{eq:appendix-map-connectivity}\\
C(f)
&=
\mathbb{E}_{G\sim p_f(G)}[C(G)]
\label{eq:appendix-connectivity}
\end{align}
The geometric mean equals one for a connected graph and decreases when free
space is fragmented. Because every component contributes multiplicatively, a
large component cannot obscure small isolated regions; among graphs with the
same number of components, the score is higher when free space is distributed
more evenly. Figure~\ref{fig:appendix-connectivity} illustrates the resulting
map-level score. We estimate $C(f)$ over the sampled graphs. All 80 valid generators passed the connectivity
check ($C(f)\geq 0.1$).

Two unique 32-agent start-goal assignments are sampled per graph, yielding 200
diagnostic scenarios per generator. The expert receives 10 seconds per
scenario and a 256-step execution horizon. For a scenario $I$ with $n$ agents
and horizon $H$, let $T_i^\rho(I)$ be agent $i$'s arrival time under solver
$\rho$, with $T_i^\rho(I)=H$ when the agent does not arrive before the horizon.
We compute
\begin{equation}
\begin{aligned}
\operatorname{CSR}_{\rho}(I)
&=\prod_{i=1}^{n}\mathbb{I}\!\left[T_i^\rho(I)<H\right] \\
\operatorname{ISR}_{\rho}(I)
&=\frac{1}{n}\sum_{i=1}^{n}\mathbb{I}\!\left[T_i^\rho(I)<H\right] \\
\operatorname{SoC}_{\rho}(I)
&=\sum_{i=1}^{n}T_i^\rho(I)
\end{aligned}
\label{eq:appendix-scenario-metrics}
\end{equation}
CSR averages all 200 scenarios for both solvers. Expert ISR and SoC average
only scenarios in which the expert brings every agent to its goal. Policy ISR and SoC average all 200 scenarios.
If expert CSR is below 0.5, we skip fine-tuning without computing the gap.

The expert-policy allocation score is
\begin{equation}
\begin{aligned}
A_t(f)&={}
\bigl[\operatorname{CSR}_{\mathcal{E}}(f)
-\operatorname{CSR}_{\pi_t}(f)\bigr]\\
&+\bigl[\operatorname{ISR}_{\mathcal{E}}(f)
-\operatorname{ISR}_{\pi_t}(f)\bigr]\\
&+\operatorname{clip}\left(
\frac{\operatorname{SoC}_{\pi_t}(f)
-\operatorname{SoC}_{\mathcal{E}}(f)}
{\operatorname{SoC}_{\mathcal{E}}(f)},
0,\tau_{\mathrm{clip}}
\right)
\end{aligned}
\label{eq:appendix-allocation}
\end{equation}
CSR and ISR lie in $[0,1]$, so each success-rate difference is bounded. The
relative SoC excess is normalized by expert SoC but can still be much larger
than one when the current policy is substantially less efficient. We therefore
use $\tau_{\mathrm{clip}}=3$ to prevent the SoC term from overwhelming the two
success terms. Policy adaptation is allocated when
$A_t(f)\geq\tau_{\mathrm{alloc}}=0.3$. In the evolution trajectory reported in
the main paper, this threshold separates the dense low-gap region and restricts
expensive adaptation to the smaller subset of generators with pronounced
expert-policy mismatch. Connectivity and solver diagnostics remain available
to semantic reflection for every evaluated generator.

\subsection{Expert-Trajectory Dataset}

For an allocated generator $f$, the system samples fresh 32-agent graphs and
start-goal assignments. We draw the side length of each square map uniformly
from $\{24,26,28,30,32\}$. Scenarios solved by the expert within 10 seconds and a
128-step trajectory limit are retained until the finite collection
$\mathcal{S}_f=(I_1,\ldots,I_{2050})$ has been formed. Each scenario contributes
one joint expert trajectory. If $T_k$ is the length of the expert trajectory on
$I_k$, the generator-specific dataset is the concatenation
\begin{equation}
\mathcal{D}_{f}
=\biguplus_{k=1}^{2050}
\biguplus_{t=0}^{T_k-1}
\biguplus_{i=1}^{32}
\left\{\left(o^{(k)}_{i,t},a^{\mathcal{E},(k)}_{i,t}\right)\right\}
\label{eq:appendix-generator-dataset}
\end{equation}
where $\uplus$ preserves repeated observation-action examples, so
$\mathcal{D}_{f}$ is a multiset.
A procedural generator affects imitation learning only through
$\mathcal{D}_{f}$: its graph distribution changes which local observations,
agent interactions, and expert actions appear in the training data. The policy
does not receive a generator label or source code.

\section{Appendix E: Stable Policy Adaptation}
\label{sec:appendix-adaptation}

\subsection{Adaptation Configuration}

Each update combines generator-specific demonstrations with replay data from
the maze, house, and random distributions used in pretraining.
Table~\ref{tab:appendix-data-partitions} summarizes the data sources used by
generator evaluation, adaptation, validation, and final testing.

\begin{table}[!htbp]
\centering
\scriptsize
\setlength{\tabcolsep}{2.5pt}
\begin{tabularx}{\columnwidth}{@{}L{0.24\columnwidth}L{0.29\columnwidth}>{\raggedright\arraybackslash}X@{}}
\toprule
\textbf{Data} & \textbf{Scale} & \textbf{Role} \\
\midrule
Diagnostics & 200 scenarios per generator, 32 agents &
Measure structure and the expert-policy allocation score; supply reflection
evidence \\
Generator demonstrations & 2,050 scenarios; 16 of 32 minibatch samples &
Supply generator-specific expert supervision \\
Pretraining-distribution replay & 16 of 32 minibatch samples: 8 maze, 4 house,
4 random &
Retain supervision from the pretraining distributions \\
Validation scenarios & 604 fixed scenarios, 64-256 agents &
Select intermediate policies and accept updates \\
Test scenarios & 1,920 fixed scenarios, 32-512 agents &
Evaluate only the final policies \\
\bottomrule
\end{tabularx}
\caption{Data sources and their roles in generator evaluation, policy
adaptation, validation, and final testing.}
\label{tab:appendix-data-partitions}
\end{table}

Let
$\mathcal{D}^{f}_{\mathrm{train}}
=\mathcal{D}_{f}\uplus\mathcal{D}_{\mathrm{replay}}$, where the batch
composition in Table~\ref{tab:appendix-finetune-settings} determines the
sampling weights. The adaptation objective is
\begin{equation}
\begin{split}
\mathcal{L}(\pi)={}&
\mathbb{E}_{(o,a)\sim\mathcal{D}^{f}_{\mathrm{train}}}
\left[-\log\pi(a\mid o)\right] \\
&+\lambda_{\mathrm{KL}}\,
\mathbb{E}_{o\sim\mathcal{D}^{f}_{\mathrm{train}}}
\left[
D_{\mathrm{KL}}\!\left(
\pi_{\mathrm{ref}}(\cdot\mid o)\,\|\,\pi(\cdot\mid o)
\right)
\right]
\end{split}
\label{eq:appendix-adaptation-objective}
\end{equation}
where $\pi_{\mathrm{ref}}$ is the policy before the current update. Replay
retains direct supervision on the original training distribution, while KL
regularization limits abrupt changes in the policy distribution.

\begin{table}[!htbp]
\centering
\small
\begin{tabularx}{\columnwidth}{@{}p{0.40\columnwidth}X@{}}
\toprule
\textbf{Setting} & \textbf{Value} \\
\midrule
Initial policy & LC-MAPF, 800k-step model \\
Maximum update length & 20,000 optimization steps \\
Batch composition & 8 maze, 4 house, 4 random, 16 generator-specific \\
Optimizer handling & Reset for every generator update \\
Learning rate & $3\times10^{-4}$ \\
KL reference & Policy before the current generator update \\
KL weight & 0.10 \\
Validation interval & 2,000 steps \\
Policy selection & Lowest validation-set SoC \\
Policy-update margin & $\Delta(f)>100$ \\
\bottomrule
\end{tabularx}
\caption{Policy-adaptation settings used during evolutionary search.}
\label{tab:appendix-finetune-settings}
\end{table}

\subsection{Validation and Sequential Updates}

The fixed validation set $\mathcal{V}$ contains 604 scenarios and uses a
512-step horizon. Its MovingAI portion contains 128 fixed
$64\!\times\!64$ city-map crops at each of
$\{64,128,192,256\}$ agents, giving 512 scenarios. The warehouse portion
contains 23 fixed layouts at the same four agent counts, giving 92 scenarios.

\begin{figure}[!t]
\centering
\includegraphics[width=\columnwidth]{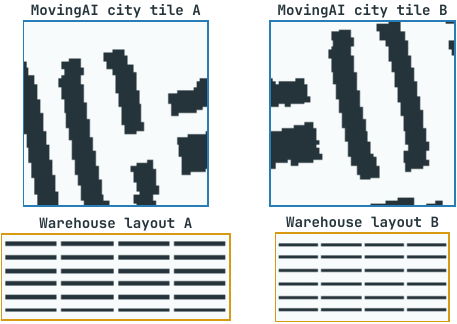}
\caption{Representative graph layouts from the fixed validation set. The top
row shows two $64\!\times\!64$ MovingAI Berlin crops; the bottom row shows
warehouse layouts with different cross-aisle spacing. Each layout is paired
with fixed start-goal assignments at 64, 128, 192, and 256 agents.}
\label{fig:appendix-validation-layouts}
\end{figure}

Figure~\ref{fig:appendix-validation-layouts} illustrates the two validation
domains. The city maps test irregular geometry and long routes, while the
warehouse layouts emphasize repeated aisles, intersections, and merge points.
We retain separate domain means so that the more numerous city scenarios do
not dominate policy selection.

Within each validation domain $\mathcal{S}$, we first average the
horizon-penalized scenario costs from
Equation~\ref{eq:appendix-scenario-metrics}:
\begin{equation}
\operatorname{SoC}_{\pi}(\mathcal{S})
=\frac{1}{|\mathcal{S}|}
\sum_{I\in\mathcal{S}}\operatorname{SoC}_{\pi}(I)
\label{eq:appendix-set-soc}
\end{equation}
Validation then gives equal weight to the city and warehouse subset means:
\begin{equation}
\operatorname{SoC}_{\pi}(\mathcal{V})
=\tfrac12\operatorname{SoC}_{\pi}(\mathcal{V}_{\mathrm{city}})
+\tfrac12\operatorname{SoC}_{\pi}(\mathcal{V}_{\mathrm{warehouse}})
\label{eq:appendix-validation-soc}
\end{equation}
Among the policies evaluated every 2,000 steps, the one with the lowest
validation SoC is selected. If $\pi$ is the policy before adaptation and
$\pi'$ the selected policy, then
\begin{equation}
\Delta(f)
=\operatorname{SoC}_{\pi}(\mathcal{V})
-\operatorname{SoC}_{\pi'}(\mathcal{V})
\label{eq:appendix-policy-improvement}
\end{equation}
The active policy is replaced only when $\Delta(f)>100$. This margin prevents
small validation fluctuations from changing the policy that defines later
expert-policy comparisons.

Table~\ref{tab:appendix-data-partitions} summarizes the partitions and their
distinct roles.

\subsection{Stable-Adaptation Ablations}

\begin{figure}[!t]
\centering
\includegraphics[width=\columnwidth]{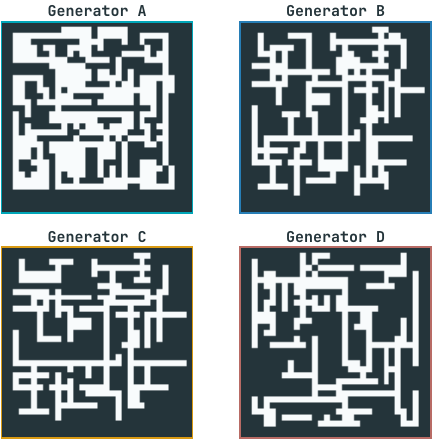}
\caption{Representative outputs of the four evolved procedural generators used
for the stable-adaptation study. Each graph is produced by executing its
generator program with seed 0. Dark cells are obstacles and light cells are
free.}
\label{fig:appendix-ablation-generators}
\end{figure}

We study adaptation on four expert-trajectory datasets collected from the
evolved generators in Figure~\ref{fig:appendix-ablation-generators}. Generators
A and B produce useful policy updates, whereas adaptation on C and D degrades
validation performance. Notably, B and D produce visually similar
corridor-dominated samples despite their different downstream effects. This
contrast shows that the training utility of a procedural generator cannot be
inferred from the appearance of one sampled graph alone. Each run starts from
the same LC-MAPF policy and trains for 20,000 steps.

Table~\ref{tab:appendix-adaptation-ablation} compares the eight fine-tuning
settings at the final checkpoint. The 12.5\% and 50\% generated batches
contain 4 and 16 generator-specific examples, respectively. The remaining
maze, house, and random examples number $(16,6,6)$ and $(8,4,4)$, respectively.
The optimizer reset uses a learning rate of $3{\times}10^{-4}$.

\begin{table}[t]
\centering
\scriptsize
\setlength{\tabcolsep}{1.6pt}
\begin{tabularx}{\columnwidth}{@{}>{\raggedright\arraybackslash}Xrrr@{}}
\toprule
\textbf{Fine-tuning setting} & \textbf{City} & \textbf{Warehouse} &
\textbf{Mean SoC} \\
\midrule
12.5\% generated &
\socrel{9829.7}{3.3} & \socrel{12310.5}{11.6} & \socrel{11070.1}{7.8} \\
Optimizer reset &
\socrel{9840.0}{3.4} & \socrel{12006.1}{8.8} & \socrel{10923.1}{6.3} \\
KL weight~0.03 &
\socrel{9820.4}{3.2} & \socrel{12313.0}{11.6} & \socrel{11066.7}{7.7} \\
KL weight~0.10 &
\socrel{9925.4}{4.3} & \socrel{12451.9}{12.9} & \socrel{11188.6}{8.9} \\
Frozen encoder &
\socrel{9776.1}{2.8} & \socrel{12358.5}{12.0} & \socrel{11067.3}{7.7} \\
Frozen action heads &
\socrel{10302.4}{8.3} & \socrel{12807.6}{16.1} & \socrel{11555.0}{12.5} \\
LoRA on decoder and action heads &
\socrel{10201.1}{7.2} & \socrel{13226.4}{19.9} & \socrel{11713.7}{14.0} \\
\textbf{50\% generated, KL~0.10} &
\socbase{9512.5} & \socbase{11033.1} & \socbase{10272.8} \\
\bottomrule
\end{tabularx}
\caption{Validation SoC at the final checkpoint (20,000 steps), averaged over
four generators. Percentages are increases over the bold row. Mean SoC
weights city and warehouse equally.}
\label{tab:appendix-adaptation-ablation}
\end{table}

Using 50\% generated data with a KL weight of 0.10 gives the lowest
final-checkpoint SoC on both city and warehouse maps. Its advantage is most pronounced on warehouses, where the alternatives
increase SoC by 8.8\%-19.9\%, compared with 2.8\%-8.3\% on city maps. Among
the alternatives, optimizer reset with a lower learning rate gives the
smallest mean regression. Encoder freezing is competitive on city maps but
transfers poorly to warehouses. Freezing the action heads and applying LoRA
produce the largest regressions, so they are excluded from the next study.

The settings can reach their best validation scores at different steps. A policy may improve early in fine-tuning and then regress before step 20,000.
We test this hypothesis by repeating the remaining full-panel ablations with
validation-based checkpoint selection.

Table~\ref{tab:appendix-validation-selection} uses the same 20,000-step budget,
evaluates validation SoC every 2,000 steps, and selects the checkpoint with the
lowest equal-weight validation score. The gain is
$\operatorname{SoC}_{\mathrm{final}}(\mathcal{V})
-\operatorname{SoC}_{\mathrm{selected}}(\mathcal{V})$, so positive values mean
that checkpoint selection recovers a better intermediate policy. As in
Table~\ref{tab:appendix-adaptation-ablation}, each cell reports raw SoC and a
percentage increase over the setting used during evolution (bold row).

\begin{table}[h]
\centering
\scriptsize
\setlength{\tabcolsep}{1.6pt}
\begin{tabularx}{\columnwidth}{@{}>{\raggedright\arraybackslash}Xrrr@{}}
\toprule
\textbf{Fine-tuning setting} & \textbf{City} & \textbf{Warehouse} &
\textbf{Mean SoC} \\
\midrule
KL weight~0.10 &
\socrel{9682.6}{4.6} & \socrel{11413.0}{13.4} & \socrel{10547.8}{9.2} \\
KL weight~0.03 &
\socrel{9628.1}{4.0} & \socrel{11501.0}{14.3} & \socrel{10564.6}{9.4} \\
Optimizer reset &
\socrel{9698.3}{4.8} & \socrel{11463.4}{13.9} & \socrel{10580.8}{9.6} \\
Frozen encoder &
\socrel{9596.6}{3.7} & \socrel{11591.1}{15.2} & \socrel{10593.9}{9.7} \\
50\% generated, KL~0.10 &
\socrel{9479.4}{2.4} & \socrel{10364.0}{3.0} & \socrel{9921.7}{2.7} \\
\textbf{50\% generated, KL~0.10, reset} &
\socbase{9253.9} & \socbase{10061.2} & \socbase{9657.6} \\
\bottomrule
\end{tabularx}
\caption{Validation SoC at the selected checkpoint, averaged over four
generators. The last two settings use 16 generator-specific examples per batch
of 32. Both optimizer resets use a learning rate of $3{\times}10^{-4}$.
Percentages are increases over the bold row. Mean SoC weights city and
warehouse equally.}
\label{tab:appendix-validation-selection}
\end{table}

Table~\ref{tab:appendix-validation-selection} confirms that optimization timing
accounts for a substantial part of the final-checkpoint regressions:
checkpoint selection improves 20 of 24 full-panel runs. The first four settings have 9.2\% to 9.7\% higher mean SoC than
the setting used during evolution. Freezing the encoder gives the lowest city
SoC of these four but the highest warehouse SoC. With half the batch drawn
from the generator and a KL weight of 0.10, the mean gap narrows to 2.7\%.

Combining the candidate-heavy batch, optimizer reset, lower learning rate, KL
regularization, and checkpoint selection gives the lowest SoC in both domains.
For all four generators, the validation-selected checkpoint had lower SoC than
the final checkpoint. Averaged across generators, SoC fell from 10,990.4 to
9,657.6. We use this setting during evolution.

\section{Appendix F: Evaluation Protocol}
\label{sec:appendix-test-protocol}

\subsection{Map Families and Scenario Schedule}

The test suite uses generators adapted from POGEMA and POGEMA Toolbox
\citep{skrynnik2025pogema} together with the MovingAI benchmark
\citep{sturtevant2012movingai}. Sparse and Dense Maze use a
$21\!\times\!21$ maze generator. Empty and Dense Room use a
$4\!\times\!4$ arrangement of $5\!\times\!5$ rooms, producing
$23\!\times\!23$ maps. Sparse Warehouse is a fixed $22\!\times\!23$ layout,
and Dense Warehouse uses the public $16\!\times\!23$ shelf recipe.
\texttt{ost003d} and \texttt{lak303d} are fixed $194\!\times\!194$ MovingAI
game maps; Paris and Berlin are fixed $256\!\times\!256$ city maps. Table~\ref{tab:appendix-test-schedule}
gives the small-map horizons. We omit some larger teams because the map has too few
free cells to give each agent a distinct starting position.

\begin{table}[!htbp]
\centering
\footnotesize
\setlength{\tabcolsep}{0pt}
\begin{tabular*}{\columnwidth}{@{\extracolsep{\fill}}lrrrrrrr@{}}
\toprule
& \multicolumn{7}{c@{}}{Number of agents} \\
\cmidrule(l){2-8}
Map & 32 & 64 & 96 & 128 & 160 & 192 & 224 \\
\midrule
Sparse Maze      & 256 & 256 & 256 & 384  & 512  & 768 & 1024 \\
Dense Maze       & 512 & 512 & 768 & 1280 & 2048 & - & - \\
\addlinespace[2pt]
Empty Room       & 256 & 256 & 256  & 384  & 512 & 768 & 1536 \\
Dense Room       & 512 & 768 & 1280 & 1536 & - & - & - \\
\addlinespace[2pt]
Sparse Warehouse & 256 & 256 & 256  & 384  & - & - & - \\
Dense Warehouse  & 512 & 512 & 1024 & 2048 & - & - & - \\
\bottomrule
\end{tabular*}
\caption{Horizon in steps for each map and team size. For example, 128
agents on Dense Maze have 1,280 steps to finish. Dashes mark untested
settings.}
\label{tab:appendix-test-schedule}
\end{table}

All four MovingAI maps use a horizon of 1,024 steps for teams of 64 to
192 agents in increments of 32, and 1,280 steps for teams of 384 or 512.
Only \texttt{ost003d} is also tested with 256 agents, using 1,024 steps.

Horizon increases are used only where larger agent populations require longer
execution to distinguish delayed completion from failure.
The 32 fixed start-goal assignments at each point are sampled once and shared
by all methods. Starts and goals are unique. The minimum start-goal distance is
ten for the six small-map families and unrestricted for the MovingAI maps.
Every available method receives the same graph, starts, goals, and horizon.
H-MAGAT produced no solutions on Paris because its required map-coloring
preprocessing did not finish within the 30-minute budget. We count these
scenarios as unsuccessful in full-suite end-to-end CSR. Relative SoC and
collision statistics are not defined because no policy rollouts were produced.

\subsection{Methods and Execution Semantics}

LaCAM3, the public implementation of LaCAM$^*$, is the centralized reference
and receives 30 seconds per scenario \citep{lacam32024}. Learned comparators
are the public MAGAT+ and H-MAGAT models distributed with the H-MAGAT
implementation and the released MAPF-GPT-DDG checkpoint with two million parameters
\citep{magat2021,hmagat2026,mapfgptddg2025}. LC-MAPF is the policy before
evolutionary adaptation, and Evo-MAPF is the final accepted policy.

Appendix~G reports results for Evo-MAGAT+, the MAGAT+ policy fine-tuned
with the same framework.

H-MAGAT requires a map-wide coloring before constructing its communication
hypergraph. This map-specific preprocessing can be cached for repeated
scenarios on the same graph, but it must finish before the first policy
rollout. On 32 vCPUs of an Intel Xeon Gold 6278C, coloring Berlin required
approximately 15 minutes, while coloring Paris did not finish within the
30-minute budget.

Learned policies use POGEMA \citep{skrynnik2025pogema} with four-neighbor
movement plus wait, observation radius five, soft one-step conflict handling,
and ``nothing'' on-target behavior. Conflicting actions are rejected and
become waits. CS-PIBT is
disabled in the primary protocol, so behavior after a rejected action remains
controlled by the learned policy. A rollout ends when all agents finish or the
common horizon is reached. The separate evaluation in Appendix~H applies
CS-PIBT to the learned methods shown there.

\begin{figure*}[!t]
    \centering
    \includegraphics[width=\textwidth]{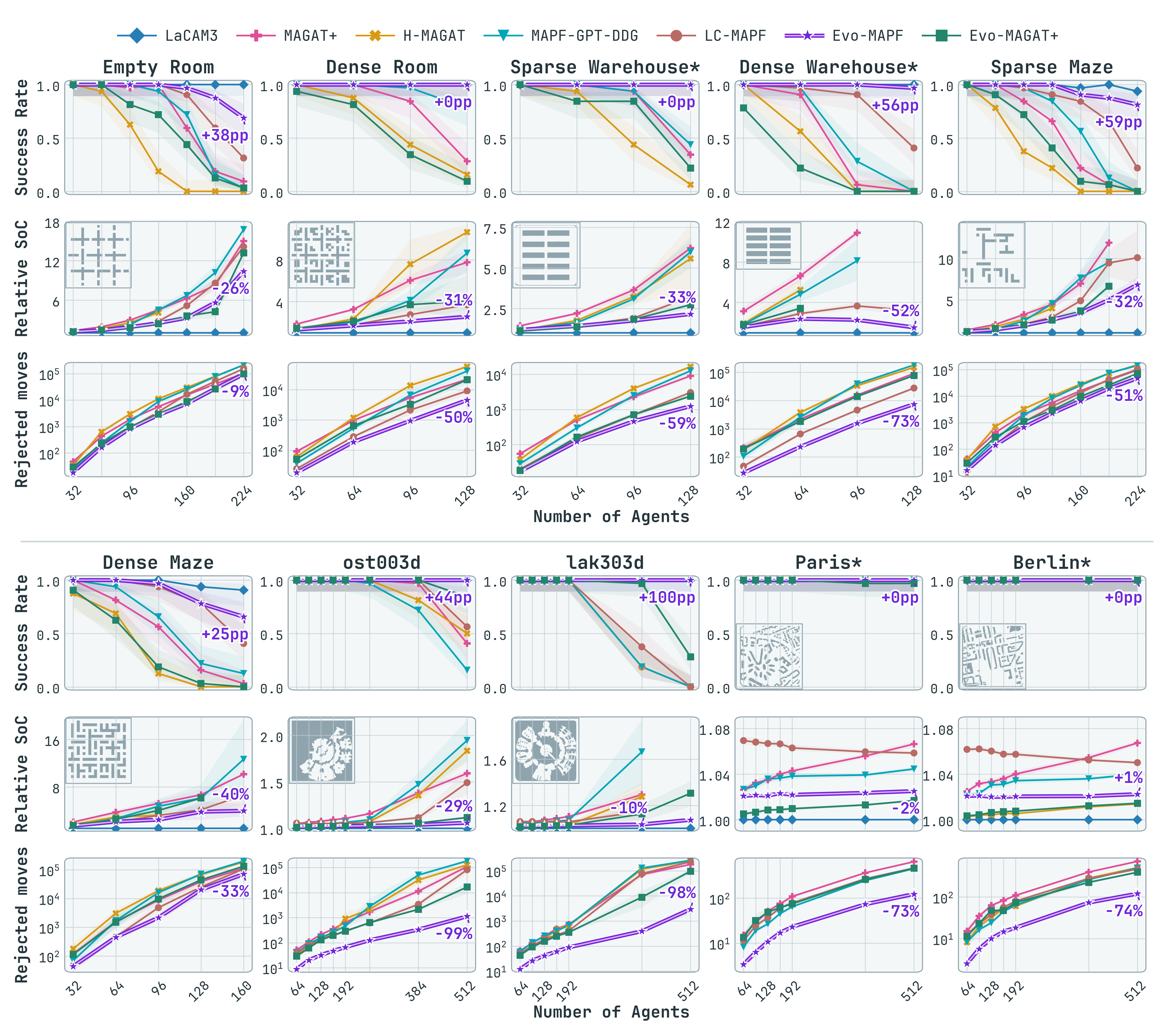}
    \caption{Direct execution on 1,920 held-out scenarios across 60 settings. Rows show
CSR, Relative SoC on scenarios jointly solved with LaCAM3, and rejected
move proposals (agent-agent and obstacle-blocked). Shaded bands show 95\% confidence intervals.
Callouts point to Evo-MAPF and compare it with the best original learned
baseline at the highest shared load per metric. H-MAGAT has no Paris curves
after 30-minute preprocessing timeouts, which count as failures in full-suite
CSR. Evo-MAGAT+ is the fine-tuned MAGAT+ policy. Asterisks mark families
represented in policy-selection validation by smaller Paris and Berlin crops
or other shelf-and-aisle warehouse layouts.}
\label{fig:appendix-full-unshielded-results}
\end{figure*}

\begin{figure*}[t]
\centering
\includegraphics[width=\textwidth]{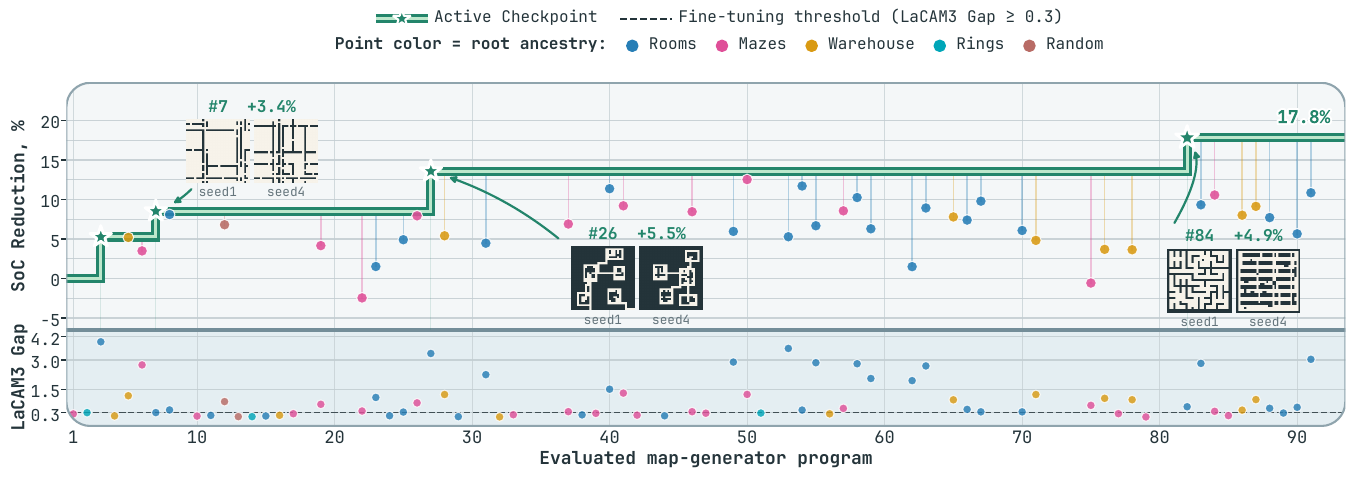}
\caption{Generator evolution for Evo-MAGAT+. The lower panel shows LaCAM3
expert--policy gaps and the 0.3 fine-tuning threshold. The upper panel shows
validation SoC reductions relative to initial MAGAT+. The green staircase
tracks the best SoC so far, with stars marking new records. The final record
at candidate~84 is the checkpoint used for held-out evaluation. Point colors show
root-generator ancestry. Paired layouts from candidates~7, 26, and 84
illustrate three generators, with gains measured from the preceding record.}
\label{fig:appendix-magat-trajectory}
\end{figure*}

\subsection{Metrics and Statistical Summaries}

CSR, ISR, and SoC follow Equation~\ref{eq:appendix-scenario-metrics}. Reaching
the horizon is unfinished, not unsolvable. SoC assigns $H$ to each unfinished
agent and therefore retains failures in unconditional cost summaries.

Relative SoC is computed only for scenarios completed by both the learned
method and LaCAM3:
\begin{equation}
\operatorname{RelSoC}
=\frac{1}{|\mathcal{J}|}\sum_{I\in\mathcal{J}}
\frac{\operatorname{SoC}_{\pi}(I)}
{\operatorname{SoC}_{e}(I)}
\label{eq:appendix-relative-soc}
\end{equation}
where $\mathcal{J}$ is the set of jointly completed scenarios. Because
$\mathcal{J}$ can differ across methods, Relative SoC is interpreted together
with CSR. The figures display a Relative-SoC point whenever
$|\mathcal{J}|\geq 1$ to expose all observed successful behavior. Aggregate
comparisons use the stricter requirement $|\mathcal{J}|\geq 16$ at a
32-scenario point.

Collision proposals are the sum of agent-agent and obstacle-blocked move
proposals over all scenarios, including unfinished ones. The metric records
rejected actions; agents do not execute these collisions. LaCAM3 is excluded
because its planner output does not provide a comparable proposal count.

Within each setting, each scenario counts as a success or failure. We use a
95\% Wilson confidence interval for the resulting success proportion. For
Relative SoC and rejected move proposals, we resample scenarios within each
setting, preserving the pairing, and take the 2.5th and 97.5th percentiles
of 10,000 bootstrap estimates. For the aggregate CSR difference, we resample
test settings 10,000 times, weighting each setting equally. All intervals
refer to the evaluated checkpoints. Aggregate Relative SoC gives equal weight
to each jointly eligible setting.

\section{Appendix G: Direct-Execution Results}
\label{sec:appendix-results}

Direct execution leaves recovery from rejected actions to the learned policy.
Figure~\ref{fig:appendix-full-unshielded-results} reports completion, Relative
SoC, and rejected move proposals across all map families and population sizes.

The gains are largest near LC-MAPF's operating limits. On Dense Warehouse
with 128 agents, CSR rises from 41\% to 97\%, Relative SoC falls from 3.19 to
1.54, and mean rejected proposals fall from 27,678 to 7,460. Both policies
solve all Dense Room scenarios at 128 agents, while Evo-MAPF reduces Relative
SoC by 31\% and rejected proposals by 50\%.

Benefits persist when both policies complete every scenario. On Sparse
Warehouse with 128 agents, Relative SoC falls from 3.21 to 2.16 and mean
rejected proposals from 3,035 to 1,241. At 512 agents on Paris and Berlin,
Evo-MAPF achieves Relative SoC of 1.025 and 1.022, respectively, and reduces
rejected proposals by 74\% on both maps.

Evo-MAPF solves every 512-agent scenario on \texttt{ost003d},
\texttt{lak303d}, Paris, and Berlin. At this load on \texttt{ost003d},
LC-MAPF reaches 56\% CSR. On \texttt{lak303d}, Evo-MAGAT+ completes 9 of
32 scenarios and the other learned comparators complete none. Relative to
LC-MAPF, Evo-MAPF reduces mean rejected proposals on \texttt{lak303d} from
228,327 to 2,941, a 99\% reduction. At the highest load in each of the ten
families, reductions range from 33\% on Dense Maze to 99\% on
\texttt{ost003d} and \texttt{lak303d}. These proposals are counted before
execution and would otherwise be converted into waits.

\subsection{Interpreting Success-Conditioned SoC}

Relative SoC measures trajectory quality only on scenarios completed by both a
learned policy and LaCAM3. Near a policy's operating limit, an estimate based
on only a few successful scenarios can look favorable because it excludes the
harder failures. Figure~\ref{fig:appendix-full-unshielded-results} shows every
point with at least one jointly completed scenario, but such low-support
estimates must be read together with CSR. A missing endpoint denotes no shared
successful scenario, not an unevaluated setting. For aggregate analysis, we
require at least 16 of 32 joint completions.

{\widowpenalty=10000
Evo-MAPF satisfies the aggregate requirement at all 60 settings, whereas
LC-MAPF satisfies it at 54. The aggregate comparison uses these 54 common
settings, so
both policies are evaluated on the same map-family and population-size points.
On this common support, mean Relative SoC decreases from 2.004 for LC-MAPF to
1.654 for Evo-MAPF. Evo-MAPF's broader eligibility additionally makes
solution-quality comparisons possible at the highest loads where \mbox{LC-MAPF} no
longer completes enough scenarios for a stable estimate.\par}

\begin{figure*}[t]
    \centering
    \includegraphics[width=\textwidth]{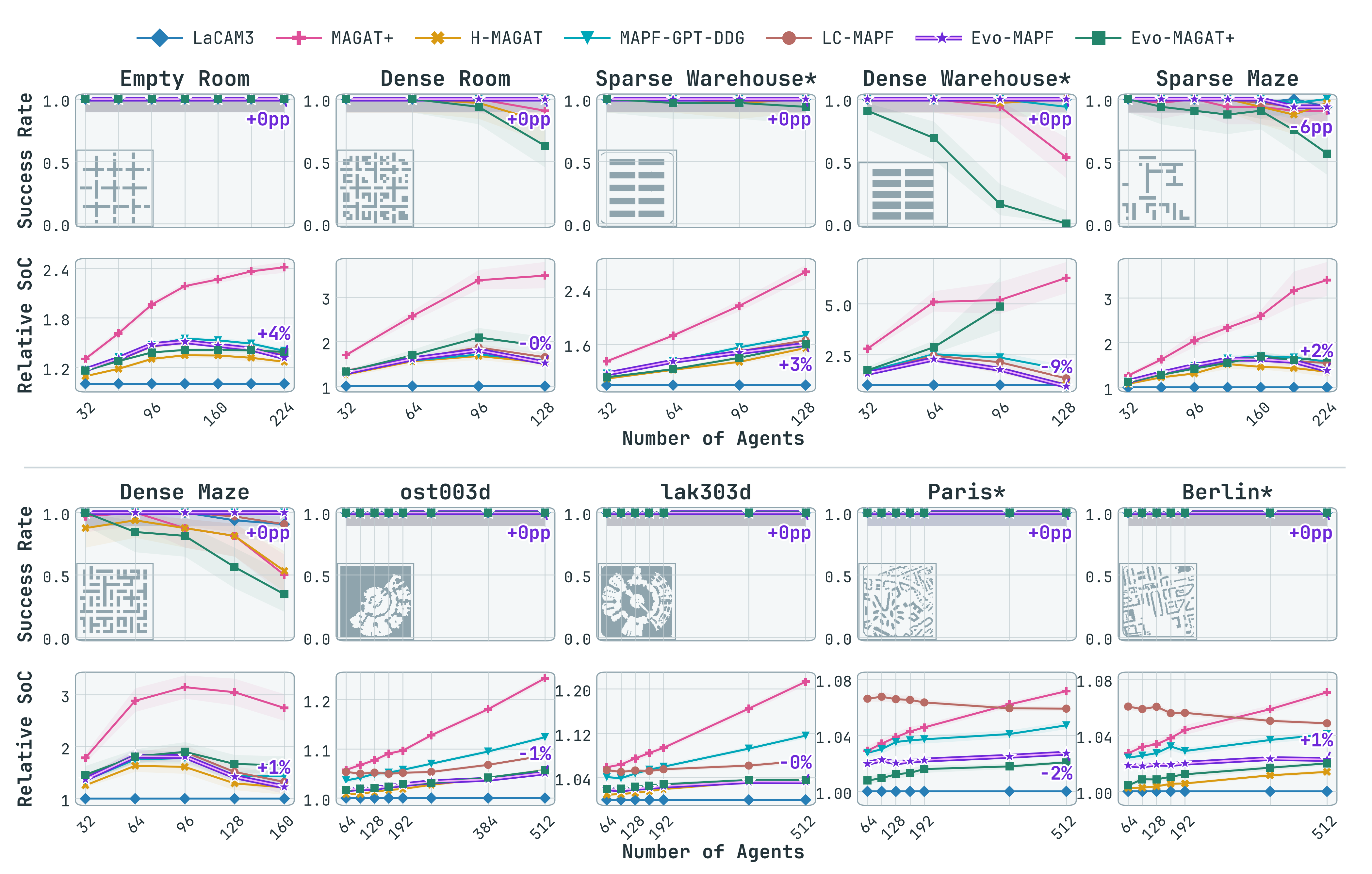}
    \caption{CS-PIBT-assisted results on the same 1,920 test scenarios%
, using the same
Evo-MAGAT+ checkpoint as in Figure~\ref{fig:appendix-full-unshielded-results}.
Rows show CSR and LaCAM3-relative SoC on joint successes.
Intervals, callouts, asterisks, and the treatment of H-MAGAT's Paris
preprocessing timeouts follow the direct-execution conventions.}
    \label{fig:appendix-cs-pibt-results}
\end{figure*}

\subsection{Application to MAGAT+}
\label{sec:appendix-magat-extension}

We apply the same framework to MAGAT+ to test whether generator evolution can improve a
policy with a different communication architecture. We keep the architecture
fixed and fine-tune the policy on expert trajectories from candidate
generators. The LaCAM3 expert--policy gap guides the allocation of fine-tuning,
and SoC on a fixed validation set measures the resulting policy improvement.

\begin{samepage}
Figure~\ref{fig:appendix-magat-trajectory} traces 93 evaluated generator
programs. Scoring the candidate checkpoints with a common evaluator gives
successive SoC records at candidates 3, 7, 26, and 84. All four descend from
room-based generators, and the map pairs illustrate how different programs
within that family sample different layouts. The final active checkpoint,
from candidate~84, reduces validation SoC by 17.82\% relative to the starting
policy.
\end{samepage}

{\clubpenalty=10000
Figure~\ref{fig:appendix-full-unshielded-results} shows Evo-MAGAT+ under direct
execution. In a paired comparison with its starting policy on the same
1,920 test scenarios, mean SoC including failures decreases by 6.37\% (from 46,547 to 43,580), while
CSR falls from 73.59\% to 71.98\%. On \texttt{ost003d} with 512 agents,
completed scenarios increase from 18 to 27 out of 32 and mean SoC decreases
by 35.1\%. In Dense Room with 128 agents, completions fall from four to three
out of 32. The cost reduction therefore transfers to a second policy
architecture, with completion gains concentrated in particular settings.
Adding CS-PIBT to the
same Evo-MAGAT+ checkpoint raises CSR to 91.1\% on this suite
(Figure~\ref{fig:appendix-cs-pibt-results}).}

\section{Appendix H: Evaluation with CS-PIBT Shielding}
\label{sec:appendix-cs-pibt}

We test each policy with CS-PIBT~\citep{veerapaneni2024improving} on the same
scenarios, with the same starts, goals, and horizons as in direct execution.
At each step, the policy's action probabilities guide the order in which the
shield tries moves for each agent. When moves conflict, the shield uses priority
inheritance and backtracking to find a collision-free joint move.
Figure~\ref{fig:appendix-cs-pibt-results} shows the results with this
centralized shield.

CS-PIBT improves CSR and lowers mean SoC for every policy
(Table~\ref{tab:appendix-cs-pibt-effect}). With the shield, Evo-MAPF and
MAPF-GPT-DDG both reach 99.8\% CSR, but their mean costs differ:
23,984 for Evo-MAPF and 25,459 for MAPF-GPT-DDG. Evo-MAPF's mean cost
is also 4.7\% below that of shielded LC-MAPF. H-MAGAT gains 31.3 percentage
points in CSR. It solves 97.2\% of the scenarios where its map coloring
finishes, or 85.9\% of the full suite when the Paris timeouts are included.

\begin{table}[ht]
\centering
\footnotesize
\setlength{\tabcolsep}{1.5pt}
\begin{tabular*}{\columnwidth}{@{\extracolsep{\fill}}lrrrrr@{}}
\toprule
& \multicolumn{3}{c}{\textbf{CSR (\%)} $\uparrow$}
& \multicolumn{2}{c}{\textbf{Mean SoC} $\downarrow$} \\
\cmidrule(lr){2-4}\cmidrule(l){5-6}
\textbf{Policy} & Direct & Shielded & $\Delta$ (pp) & Direct & Shielded \\
\midrule
MAGAT+ & 76.9 & 97.0 & $+20.1$ & 56,105 & 32,995 \\
H-MAGAT$^{\dagger}$ & 54.6 & 85.9 & $+31.3$ & 58,382 & 21,364 \\
MAPF-GPT-DDG & 79.5 & 99.8 & $+20.4$ & 59,697 & 25,459 \\
LC-MAPF & 89.6 & 99.5 & $+9.9$ & 47,066 & 25,162 \\
Evo-MAPF & 97.5 & 99.8 & $+2.3$ & 33,369 & 23,984 \\
Evo-MAGAT+ & 72.0 & 91.1 & $+19.2$ & 43,580 & 28,511 \\
\bottomrule
\end{tabular*}
\caption{Direct execution and CS-PIBT on 1,920 test scenarios.
CSR changes use unrounded rates. Mean SoC counts each unfinished agent
at the episode horizon. $^{\dagger}$H-MAGAT's 224 Paris preprocessing
timeouts count as failures for CSR. Its mean costs cover the 1,696 scenarios
with rollouts in both modes.}
\label{tab:appendix-cs-pibt-effect}
\end{table}

No method dominates every success-conditioned Relative-SoC point under
shielding. H-MAGAT obtains slightly lower ratios in some settings where both
methods have high completion. On Empty Room with 224 agents, both H-MAGAT and
Evo-MAPF achieve 100\% CSR, while their Relative SoC values are 1.27 and 1.32,
respectively. On Sparse Maze with 224 agents, H-MAGAT achieves 97\% CSR and
Relative SoC 1.35, compared with 94\% and 1.38 for Evo-MAPF. These results show
that H-MAGAT can produce slightly lower-cost solutions in some CS-PIBT-assisted
settings. Coverage remains essential to interpreting this conditional metric:
at 160 agents on Dense Maze, H-MAGAT attains 53\% CSR and Relative SoC 1.22,
while Evo-MAPF attains 100\% CSR and Relative SoC 1.23. Here the small
Relative-SoC difference is measured only over completed scenarios, whereas
Evo-MAPF solves all 32 instances.
With CS-PIBT, Evo-MAGAT+
has lower Relative SoC than MAGAT+ at all 40 settings where both policies
and LaCAM3 solve all 32 scenarios (Figure~\ref{fig:appendix-cs-pibt-results}),
with 91.1\% versus 97.0\% CSR overall.

The 512-agent \texttt{lak303d} results make this effect particularly clear.
Under direct execution, Evo-MAPF completes every scenario, Evo-MAGAT+
completes 9 of 32, and the other learned comparators complete none.
With CS-PIBT, all plotted learned methods complete all 32 scenarios, and
H-MAGAT and Evo-MAPF reach nearly identical Relative SoC values of 1.036 and
1.033. Evo-MAGAT+ also
reaches 1.036. On 128-agent \mbox{Dense Warehouse}, Evo-MAGAT+ completes no
scenarios in either mode.

The compared policies also differ in the information required by their
inference pipelines. H-MAGAT computes a map-wide coloring and constructs a
directed communication hypergraph from that coloring and the current joint
agent configuration \citep{hmagat2026}. Evo-MAPF retains LC-MAPF's
decentralized execution from local observations and bounded local
communication \citep{lcmpaf2026}. Adding CS-PIBT introduces centralized
prioritized action selection after either policy has produced its preferences.
On Paris, H-MAGAT produces no action preferences because the preceding
map-coloring stage does not finish. CS-PIBT therefore cannot recover these
scenarios: it can resolve conflicts between policy actions, but it cannot
replace a missing policy rollout.
The shielded evaluation is therefore useful for measuring assisted system
performance, while the direct-execution evaluation more directly measures the
coordination learned by the policy itself.

\section{Appendix I: Conventional-Data Fine-Tuning Control}
\label{sec:appendix-conventional-finetuning}

\paragraph{Control design.}
We ran a control experiment to test whether extra fine-tuning on conventional
procedural data can reproduce the gains from LLM-guided generator evolution.
This ablation starts from pretrained LC-MAPF and uses the same per-attempt
adaptation recipe as Evo-MAPF (Table~\ref{tab:appendix-finetune-settings}),
including base-data replay and KL regularization toward the active policy.
To test the role of data generation, we replace evolved generators with 17
conventional candidates sampled from predefined parameter ranges: seven
random, five maze, and five warehouse. Each candidate supplies 2,050
expert-solved 32-agent scenarios for 20,000 optimizer updates.

Every 2,000 updates, we score the checkpoints on the same 604 fixed validation
scenarios, weighting city and warehouse domains equally and penalizing
unfinished agents at the horizon. We accept an attempt's best checkpoint if it lowers
the active policy's validation SoC by more than 100.

\paragraph{Validation outcomes.}
Table~\ref{tab:conventional-validation} reports the best checkpoint from each
attempt and whether it was accepted. All 17 reductions use the control's initial LC-MAPF score as their baseline. Four accepted updates bring the control's
validation SoC to 9,385.7 (a 15.0\% reduction). Evo-MAPF reaches 8,917.4
(a 23.6\% reduction).

\paragraph{Held-out generalization.}
We evaluate the validation-selected control on the same 1,120 held-out
scenarios as in Figure~4 of the main paper. Despite the validation gains,
CSR falls from 86.79\% for initial LC-MAPF to 83.30\% for the control
($-3.48$ percentage points, paired 95\% interval $[-6.61,-0.45]$).

The control's mean SoC across all episodes, including failures, is 6.76\%
higher than initial LC-MAPF, with a paired 95\% interval spanning zero
($[-4.35,17.26]\%$). We estimate the intervals with 10,000 paired resamples
of the 35 test settings for these checkpoints. The main figure reports
success-conditioned Relative SoC, a different measure.

Evo-MAPF reaches 95.71\% CSR and lowers mean all-episode SoC by 30.76\%
from initial LC-MAPF. Its CSR is higher and its SoC lower than the control's
in all six map families, including \texttt{ost003d}, where conventional
fine-tuning also reduces SoC by 16.8\% from initial LC-MAPF. This broader
transfer supports the contribution of evolved training data beyond the gains
from extra fine-tuning alone.

\begin{table}[!htbp]
\centering
\small
\definecolor{ValidationGain}{HTML}{23856B}
\definecolor{ValidationLoss}{HTML}{9D625C}
\setlength{\tabcolsep}{3pt}
\begin{tabular*}{\columnwidth}{@{}r@{\hspace{7pt}}l@{\extracolsep{\fill}\hspace{6pt}}rc@{}}
\toprule
Attempt & \shortstack[l]{Training\\family} & \shortstack[r]{Validation SoC\\reduction (\%)} & \shortstack[c]{Accepted\\update} \\
\midrule
\multicolumn{2}{@{}l}{Initial LC-MAPF} & 0.0 & --- \\
\midrule
1 & Warehouse & \cellcolor{ValidationGain!7}6.6 & Yes \\
2 & Random & \cellcolor{ValidationLoss!15}$-$2.9 & No \\
3 & Random & \cellcolor{ValidationGain!4}2.3 & No \\
4 & Warehouse & \cellcolor{ValidationGain!11}10.9 & Yes \\
5 & Warehouse & \cellcolor{ValidationGain!6}6.3 & No \\
6 & Maze & \cellcolor{ValidationGain!9}9.2 & No \\
7 & Random & \cellcolor{ValidationGain!4}2.2 & No \\
8 & Random & \cellcolor{ValidationGain!7}6.5 & No \\
9 & Maze & \cellcolor{ValidationGain!10}9.6 & No \\
10 & Warehouse & \cellcolor{ValidationGain!5}3.9 & No \\
11 & Maze & \cellcolor{ValidationGain!9}8.7 & No \\
12 & Maze & \cellcolor{ValidationGain!8}8.0 & No \\
13 & Random & \cellcolor{ValidationGain!4}2.6 & No \\
14 & Maze & \cellcolor{ValidationGain!13}12.0 & Yes \\
15 & Random & \cellcolor{ValidationLoss!15}$-$0.4 & No \\
16 & Random & \cellcolor{ValidationGain!7}6.4 & No \\
17 & Warehouse & \cellcolor{ValidationGain!18}15.0 & Yes \\
\midrule
\multicolumn{2}{@{}l}{\textbf{Evo-MAPF}} & \cellcolor{ValidationGain!39}23.6 & --- \\
\bottomrule
\end{tabular*}
\caption{Extra fine-tuning control for LC-MAPF using conventional training data, with Evo-MAPF for comparison. Validation SoC reductions are relative to each run's starting policy. Accepted updates replace the active policy.}
\label{tab:conventional-validation}
\end{table}


\section{Appendix J: Discovered Generator Dataset}
\label{sec:appendix-dataset-analysis}

Evo-MAPF produces a dataset that couples evolved procedural-generator source
code with sampled MAPF scenarios, expert trajectories, structural
descriptors, and downstream policy-adaptation outcomes. Table~\ref{tab:appendix-generator-collection}
summarizes its composition by root-family ancestry. An ancestry label records
the broad construction strategy from which a lineage descends. Evolution can
replace or combine construction mechanisms, so descendants within a lineage
can produce substantially different graph structures.

\begin{table}[!htbp]
\centering
\scriptsize
\setlength{\tabcolsep}{8pt}
\begin{tabular}{@{}lrrrr@{}}
\toprule
\textbf{Root-family ancestry} & \textbf{Share} &
\textbf{Obs.Dens.} & \textbf{Branching} & \textbf{Open $2{\times}2$} \\
\midrule
Rooms / districts & 38.1\% & 50.3\% & 57.2 & 34.4 \\
Organic / random & 22.6\% & 48.6\% & 57.2 & 34.9 \\
Mazes / tunnels & 21.4\% & 43.9\% & 54.5 & 33.4 \\
Warehouse / lattice & 13.1\% & 57.7\% & 54.2 & 34.8 \\
Rings / rivers & 4.8\% & 27.4\% & 87.9 & 60.7 \\
\bottomrule
\end{tabular}
\caption{Dataset composition and structural statistics. Share is the
percentage of generator programs in each root-family ancestry. Obs.Dens.\ is the
obstacle density. Branching is the number of free cells with
3 or 4 free neighbors per 100 free cells, and Open $2{\times}2$ is the number
of fully free $2{\times}2$ regions per 100 free cells. Statistics are averaged
within each generator before ancestry aggregation.}
\label{tab:appendix-generator-collection}
\end{table}

Table~\ref{tab:appendix-generator-descriptors} provides an exploratory view of
how generator descriptors vary with downstream adaptation. We group generators
according to whether fine-tuning on their expert trajectories reduced or
increased validation SoC. Map and trajectory samples are aggregated within
each generator before the 2 outcome groups are compared. Nearby-agent pairs
have Manhattan distance at most 2, and bottleneck traversals count moves
incident to articulation cells or bridge edges.

\begin{table}[!htbp]
\centering
\small
\setlength{\tabcolsep}{3.5pt}
\begin{tabularx}{\columnwidth}{@{}>{\raggedright\arraybackslash}Xrr@{}}
\toprule
\textbf{Per-generator descriptor} &
\shortstack{\textbf{Validation SoC}\\\textbf{decreased}} &
\shortstack{\textbf{Validation SoC}\\\textbf{increased}} \\
\midrule
\multicolumn{3}{@{}l}{\textit{Evaluator measurements}} \\
Expert--policy gap & $0.820\pm0.448$ & $0.669\pm0.246$ \\
\addlinespace
\multicolumn{3}{@{}l}{\textit{Graph topology per 100 free cells}} \\
Open $2\times2$ regions & $27.6\pm13.8$ & $29.2\pm16.8$ \\
Branching cells & $49.9\pm13.6$ & $51.1\pm20.8$ \\
Articulation cells & $17.3\pm3.1$ & $23.7\pm18.9$ \\
\addlinespace
\multicolumn{3}{@{}l}{\textit{Expert-trajectory interactions}} \\
Wait actions / agent-step & $0.537\pm0.048$ & $0.544\pm0.046$ \\
Nearby-agent pairs / step & $22.59\pm7.69$ & $20.93\pm7.15$ \\
Crossings / step & $1.953\pm1.001$ & $1.809\pm1.044$ \\
$2\times2$ rotations / step & $0.151\pm0.117$ & $0.115\pm0.108$ \\
Bottleneck traversals / step & $5.588\pm1.516$ & $6.530\pm3.429$ \\
\bottomrule
\end{tabularx}
\caption{Generator descriptors by validation SoC outcome after fine-tuning on
each generator's expert trajectories. We first aggregate map and trajectory
samples within each generator, then report mean $\pm$ standard deviation
across generators in each group.}
\label{tab:appendix-generator-descriptors}
\end{table}

Generators associated with lower validation SoC contain somewhat more
nearby-agent pairs, crossing events, and $2\times2$ rotations on average,
while their articulation density and bottleneck traversal rate are lower.
Substantial variation remains across the outcome groups, indicating that no
individual descriptor is sufficient to identify useful training data. The
dataset connects these structural and behavioral summaries to downstream
policy outcomes, allowing generator utility to be studied beyond visual map
categories alone.

\section{Appendix K: Extended Related Work}
\label{sec:appendix-related}

\subsection{Learnable MAPF Methods}

Early learnable MAPF methods established that a shared policy can coordinate
agents from local observations. PRIMAL combines reinforcement learning with
occasional imitation of a centralized planner, and PRIMAL2 extends this
approach to lifelong operation with conventions for resolving corridor
interactions \citep{sartoretti2019primal,primal22020}. Subsequent work makes
communication an explicit learned component. DCC uses a request-reply protocol
and learns which neighbors can alter an agent's decision, limiting redundant
messages during decentralized execution \citep{dcc2021}. SCRIMP uses a modified
transformer to fuse messages among agents, together with value-based
tie-breaking and intrinsic rewards for difficult partially observed
interactions \citep{scrimp2023}. These methods primarily change how a policy
represents and exchanges information during execution.

Graph-based methods impose additional structure on this exchange. MAGAT applies
graph attention to messages from nearby agents, while H-MAGAT constructs
directed hyperedges to represent interactions involving more than two agents
\citep{magat2021,hmagat2026}. LC-MAPF incorporates several rounds of bounded
local communication into a transformer policy, allowing information to
propagate beyond one agent's observation while preserving decentralized
execution \citep{lcmpaf2026}. Hybrid methods assign a different role to the
learned policy. Learn to Follow combines local policy predictions with
decentralized planning, whereas LaGAT uses MAGAT predictions to guide successor
generation inside LaCAM \citep{learnfollow2023,lagat2025}. Their online search
components can correct policy proposals, so their inference contract differs
from direct execution of a learned policy.

MAPF-GPT demonstrated that large-scale behavioral cloning alone can produce a
strong decentralized solver by converting LaCAM solutions into local
observation-action pairs and training a transformer on approximately one
billion such pairs \citep{mapfgpt2024}. MAPF-GPT-DDG subsequently showed that a
small pretrained model can be improved through targeted expert correction
\citep{mapfgptddg2025}. LC-MAPF develops the complementary architectural
direction by adding latent local communication to a pretrained imitation
policy. Collectively, these results establish architecture, communication, and
data acquisition as important sources of progress. Evo-MAPF studies another
source: the procedural distribution from which expert trajectories are
collected.

\subsection{Training Distributions and MAPF Curricula}

The training distributions used by these methods are specified before policy
optimization. MAGAT trains on $20\times20$ randomly obstructed grids with ten
agents and a fixed obstacle density \citep{magat2021}. H-MAGAT and LaGAT use
datasets containing 20\% randomly obstructed scenarios and 80\% maze scenarios
\citep{hmagat2026,lagat2025}. In the final MAPF-GPT training corpus, 90\% of the
observation-action pairs originate from maze generators and 10\% from random
generators \citep{mapfgpt2024}. LC-MAPF expands the set of prescribed sources:
its dataset combines maze, random, and house scenarios in a 60/20/20
proportion \citep{lcmpaf2026}. These choices provide large and diverse corpora,
but the relative frequency of coordination situations follows the selected
generators and their manually chosen mixture.

MAPF-GPT-DDG addresses which states should receive additional expert
supervision. It executes the current policy, detects states associated with
large changes in approximate solution cost, obtains short corrective
trajectories from a more accurate solver, and mixes the resulting data with
the original corpus to limit forgetting \citep{mapfgptddg2025}. This follows
the broader principle of querying an expert on states encountered by the
learned policy \citep{ross2011reduction}, but improves data efficiency by
concentrating the query on selected trajectory segments. In the resulting fine-tuning data, 10\% of the observation-action pairs come from random maps and 90\% from mazes. DDG and
Evo-MAPF therefore operate on complementary parts of the data pipeline: DDG
selects informative states within generated scenarios, while Evo-MAPF
optimizes the procedural generators that determine which scenarios and
interaction patterns reach the expert.

MAPF curriculum methods modify task difficulty more directly. CACTUS expands
the distance between starts and goals as policy competence increases, while
PARCEL grows the spatial regions across which agents must coordinate
\citep{cactus2024,parcel2026}. Both organize experience inside prescribed map
sources. VAULT learns a variational autoencoder from an existing map corpus and
searches the resulting latent space for maps that support reinforcement-learning
progress \citep{vault2025}. Its generated curricula are consequently restricted
by the learned representation and its source corpus. Evo-MAPF searches
executable generator code and measures a generator through expert-supervised
policy improvement on a fixed validation set. This permits the search to alter
the procedural rules that determine topology, while retaining downstream MAPF
performance as the selection criterion.

\subsection{Environment Design}

Environment-design research provides a broader view of adapting training
experience. PAIRED uses regret between protagonist and antagonist policies to
select environments that expose differences in competence
\citep{paired2020}. DiCoDe uses critic-guided diffusion to co-design
environment configurations and multi-agent reinforcement-learning policies
\citep{dicode2025}. Dreaming in Code uses a foundation model to synthesize
executable Craftax levels and conditions later generation on agent competence
to sustain long-horizon curriculum progression \citep{dreamingincode2026}.
These approaches evaluate environments through reinforcement-learning signals
such as regret, return, or learnability. In Evo-MAPF, each program induces a
stochastic family of MAPF scenarios, an expert converts sampled scenarios into
demonstrations, and utility is determined by the resulting policy's validation
performance. The discovered scenario distribution is therefore grounded in
the solution quality of an expert-supervised MAPF policy.

\subsection{LLM-Guided Program Evolution}

LLM-guided program evolution supplies the search machinery for this
distribution-design problem. FunSearch and AlphaEvolve condition code
generation on selected programs and evaluator outcomes, using measured
performance to determine which programs re-enter the evolutionary context
\citep{funsearch2024,alphaevolve2025}. OpenEvolve can propagate metrics,
execution errors, artifacts, textual evaluator feedback, and optional LLM
feedback into later prompts \citep{openevolve2025}. ShinkaEvolve periodically
summarizes successful evaluations in a population-level meta-scratchpad that
provides recommendations for subsequent mutations
\citep{shinkaevolve2025}. These systems establish that program archives can
carry both executable solutions and textual evidence across generations.

GigaEvo separates this semantic evidence into candidate and transition
summaries \citep{gigaevo2025}. Candidate Reflection compresses a generator's
source code, metrics, failures, and observed behavior. Lineage Reflection
compares parent and child code together with their metric changes, converting
an individual transition into a reusable mutation lesson. This transition
analysis semantically interprets evolutionary provenance; a stored parent
identifier alone does not provide the same information. OpenEvolve's standard
feedback path directly replays evaluator artifacts, while ShinkaEvolve's
meta-scratchpad operates periodically at the population level. GigaEvo's two
summaries are attached to individual candidates and parent-child transitions.
Their role is to condense evaluation evidence into targeted context for future
generation, while measured evaluator outcomes determine program fitness.

EvoX addresses a separate search decision by evolving the program that samples
parents and context from the archive \citep{evox2026}. Its meta-search can
redirect the inner evolution toward underexplored families or refine productive
lineages as progress changes, balancing exploration and exploitation beyond a
fixed archive-sampling rule. Evo-MAPF combines EvoX sampling with Candidate and
Lineage Reflection. Semantic memory changes what evidence the generator sees;
meta-search changes which evolutionary history is selected for the next
mutation.

\end{document}